\documentclass[pdflatex,sn-mathphys-num,iicol]{sn-jnl}

\usepackage[utf8]{inputenc} 
\usepackage[T1]{fontenc}    
\usepackage{url}            
\usepackage{booktabs}       
\usepackage{amsfonts}       
\usepackage{nicefrac}       
\usepackage{microtype}      
\usepackage{xcolor}         
\usepackage{xspace}
\usepackage{graphicx}
\usepackage{subcaption}
\usepackage[most]{tcolorbox}
\usepackage{enumitem}
\usepackage{pifont}
\usepackage{multirow}
\usepackage{bbm}
\usepackage[dvipsnames]{xcolor}
\usepackage[normalem]{ulem}

\usepackage{pgfplots}
\usepackage{tabularx}

\usepackage[export]{adjustbox}
\usepackage{float}
\usepackage{bbding}

\usepackage{wrapfig}

\usepackage[capitalize,noabbrev]{cleveref}

\usepgfplotslibrary{groupplots,fillbetween}
\usetikzlibrary{calc}
\usetikzlibrary{arrows.meta,patterns,backgrounds,decorations.pathreplacing,calc,positioning,shapes.geometric}
\pgfplotsset{compat=1.18}

\newcommand{\ie}{\textit{i.e.\xspace}}
\newcommand{\eg}{\textit{e.g.\xspace}}

\newtcolorbox{widebox}[2][]{
    enhanced jigsaw,
    breakable,
    width=\textwidth,
    colback=white,
    title={#2},
    float*=ht,      
    #1
}

\definecolor{colorPrompt}{HTML}{009E73}

\DeclareCaptionType[within=none]{promptbox}[Prompt][List of prompts]

\newtcolorbox{prompt}[4][]{
  breakable,
  colback=colorPrompt!5!white,
  colframe=colorPrompt!75!black,
  fonttitle=\bfseries\small,
  fontupper=\small,
  title={#2},
  after={\captionsetup{type=promptbox}\captionof{promptbox}{#3}\label{#4}\vspace{3mm}},
  #1
}

\newcommand{\ours}{\texttt{PRE-ACT+}\xspace}

\definecolor{myblue}{rgb}{0.19, 0.55, 0.91}
\definecolor{myred}{rgb}{0.82, 0.1, 0.26}
\definecolor{MyGreen}{RGB}{0, 104, 55} 
\definecolor{MyRed}{RGB}{248, 3, 7} 
\definecolor{MyYellow}{RGB}{180, 180, 0} 
\newcommand{\cmark}{{\textcolor{MyGreen}{\ding{51}}}}%
\newcommand{\xmark}{{\textcolor{MyRed}{\ding{55}}}}%

\definecolor{mplmagenta}{RGB}{255,0,255}
\definecolor{mplcyan}{RGB}{0,255,255}
\definecolor{mpllime}{RGB}{0,255,0}

\definecolor{dodgerblue}{RGB}{30,144,255}
\definecolor{linkblue}{RGB}{0,84,147}

\usepackage{graphicx}
\usepackage{pgfplots}
\usetikzlibrary{calc}
\pgfplotsset{compat=1.18}

\definecolor{PreActBlue}{HTML}{2166AC}
\definecolor{PreActHorizon}{HTML}{E8B24A}
\definecolor{PreActGray}{HTML}{62666D}
\newlength{\PreActFrameHeight}

\newcommand{\PreActFrame}[4]{%
  \begin{minipage}[t]{0.245\linewidth}
    \centering
    \setlength{\PreActFrameHeight}{0.703125\linewidth}
    \parbox[c][\PreActFrameHeight][c]{\linewidth}{%
      \centering
      \IfFileExists{#1}{%
        \includegraphics[width=\linewidth,height=\PreActFrameHeight,
          keepaspectratio]{#1}%
      }{%
        \begin{tikzpicture}
          \path[fill=black!5] (0,0)
            rectangle (\linewidth,\PreActFrameHeight);
          \node[font=\footnotesize,text=PreActGray]
            at (.5\linewidth,.5\PreActFrameHeight) {Frame #2};
        \end{tikzpicture}%
      }%
    }\par\vspace{2pt}
    {\footnotesize\textbf{#2}\enspace #3\par}
  \end{minipage}%
}

\newcommand{\bx}{\mathbf{x}}

\newcommand{\bz}{\mathbf{z}}

\newcommand{\bm}{\mathbf{m}}

\newcommand{\cZ}{\mathcal{Z}}

\newcommand{\tabref}[1]{Table~\ref{#1}}

\makeatletter
\DeclareRobustCommand\onedot{\futurelet\@let@token\@onedot}
\def\@onedot{\ifx\@let@token.\else.\null\fi\xspace}
\def\eg{e.g\onedot} 
\def\ie{i.e\onedot}

\makeatother

\newcommand{\xdownarrow}[1]{%
  {\left\downarrow\vbox to #1{}\right.\kern-\nulldelimiterspace}
}

\newcommand{\xuparrow}[1]{%
  {\left\uparrow\vbox to #1{}\right.\kern-\nulldelimiterspace}
}

\newcommand{\boldparagraph}[1]{\vspace{0.15cm}\noindent{\bf #1.} }

\newcommand{\boldquestion}[1]{\vspace{0.2cm}\noindent{\bf #1} }

\definecolor{myred}{RGB}{178, 34, 34}
\definecolor{mygreen}{RGB}{34, 139, 34}
\definecolor{relacs}{RGB}{184, 84, 80}
\definecolor{internvl}{RGB}{22, 153, 213}
\definecolor{vista}{RGB}{59, 125, 35}

\usepackage[table]{xcolor}
\usepackage{multirow}
\usepackage{makecell}
\usepackage{bbding}

\usepackage{amsmath,amsfonts,bm}

\def\eqref#1{equation~\ref{#1}}

\def\1{\bm{1}}

\DeclareMathAlphabet{\mathsfit}{\encodingdefault}{\sfdefault}{m}{sl}
\SetMathAlphabet{\mathsfit}{bold}{\encodingdefault}{\sfdefault}{bx}{n}

\begin{document}

\title[Article Title]{PRE-ACT+: Anticipating Accidents with Continuous Risk Supervision}

\author[1]{\fnm{Samet} \sur{Hicsonmez}}\email{samet.hicsonmez@gmail.com}

\author[2]{\fnm{Eray} \sur{Çakar}}\email{ecakar20@ku.edu.tr}

\author[3]{\fnm{Nermin} \sur{Samet}}\email{nermin.samet@valeo.com}
\equalcont{Equal contribution for senior authorship.}

\author*[2]{\fnm{Fatma} \sur{Güney}}\email{fguney@ku.edu.tr}
\equalcont{Equal contribution for senior authorship.}

\affil[1]{\orgname{Independent Researcher}, \orgaddress{\state{Paris}, \country{France}}}

\affil[2]{\orgdiv{Department of Computer Engineering, KUIS AI}, \orgname{Koc University}, \orgaddress{\state{Istanbul}, \country{Turkey}}}

\affil[3]{\orgname{Valeo.ai}, \orgaddress{\state{Paris}, \country{France}}}

\abstract{Accident anticipation aims to recognize early signs of an impending crash while avoiding false alarms during normal driving. Most existing approaches use binary supervision, which does not explicitly capture how risk evolves as an accident approaches. Building on our prior model PRE-ACT, we propose \ours, which directly predicts continuous accident risk without auxiliary classification or preference-ranking objectives. We supervise the model with a continuous target that increases with temporal proximity to the collision. Experiments on the CAP and DADA subsets of MM-AU, Nexar, and DAD demonstrate improved anticipation performance over PRE-ACT and other baselines. We further show that pretraining on the large-scale CAP dataset improves downstream performance after fine-tuning on target datasets. To assess behavior throughout each sequence, we complement our previously introduced Separation Score with measures of pre-anomaly score variability and Temporal Ordering Accuracy (TOA), which quantifies how consistently predictions remain non-decreasing after anomaly onset. Together, these measures assess premature risk activation, score variability, and temporal ordering beyond conventional anticipation metrics. Code and pretrained models are available at {\url{https://github.com/giddyyupp/PRE-ACT-plus}}.
}


\maketitle

\section{Introduction}
\label{sec:intro}

Despite recent advances in autonomous driving~\cite{jia2025drivetransformer, guo2025ipad,kirby2026driving}, deploying these systems reliably in the real world remains challenging due to the lack of preventive mechanisms in safety-critical scenarios~\cite{nayal2023rba,vojivr2024pixood,galesso2024diffusion,shoeb2025out,gerstenecker2026fail2drive}. In this paper, we take a safety-first approach and propose a method to anticipate accidents early enough to support preventive action. Given videos capturing the moments leading up to an accident, our goal is to develop an online monitoring system that recognizes early anomalous cues and issues warnings at each time step. Beyond the timely and accurate detection of anomalous cues, a key challenge is minimizing false alarms to ensure the system remains reliable and practical for real-world deployment.

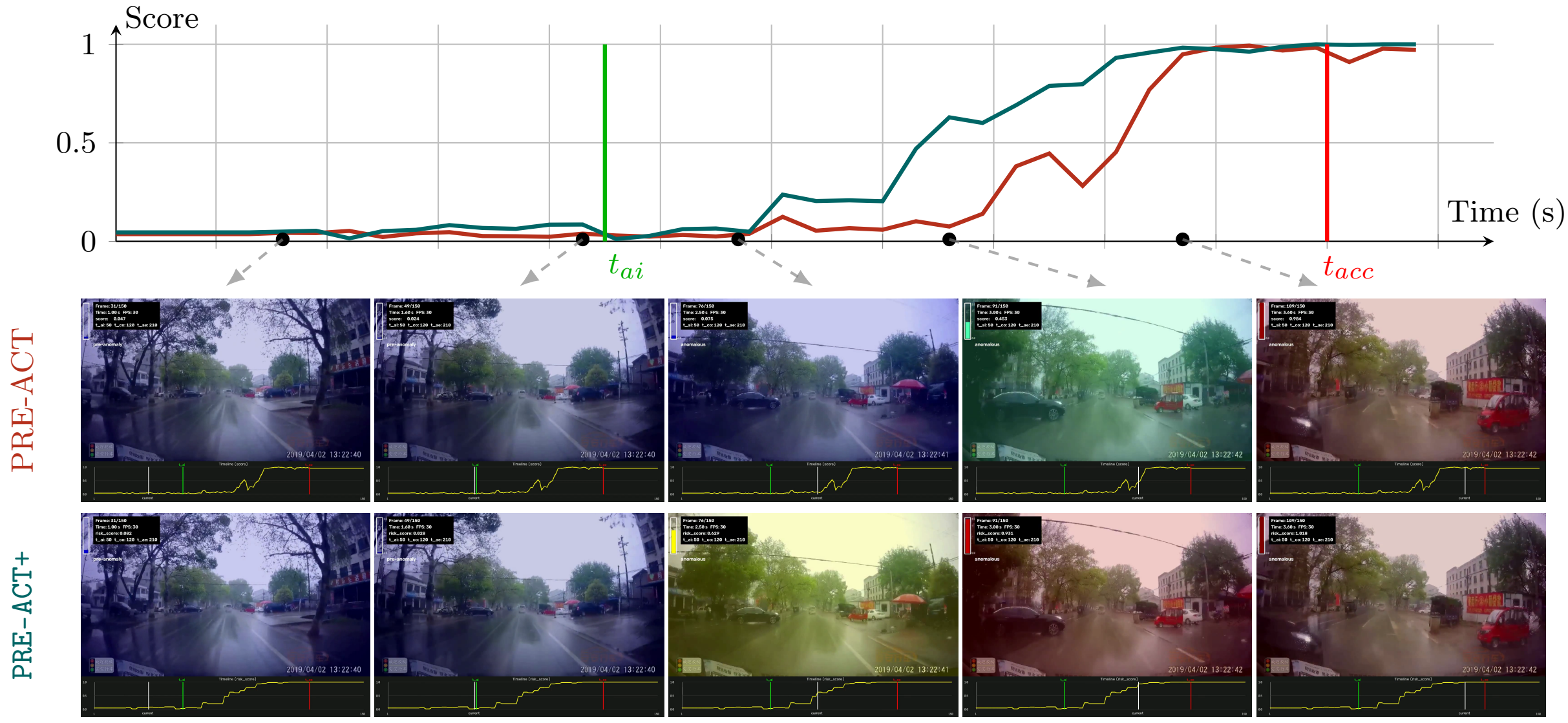
\begin{figure*}
\centering
\begin{tikzpicture}

\def\assetdir{figures/teaser_data/11_9388_c2e0670f}
\def\imgw{0.185\textwidth}
\def\xgap{0.188\textwidth}

\def\timeliney{2.2}
\def\bcey{-3.80}
\def\oursy{-6.0}

\node[rotate=90, anchor=center, text=BrickRed, font=\small]
  at (-0.13\textwidth,\bcey) {PRE-ACT};

\node[rotate=90, anchor=center, text=teal!80!black, font=\small]
  at (-0.13\textwidth,\oursy) {\ours};

\node (bce16) at (0*\xgap,\bcey) {\includegraphics[width=\imgw]{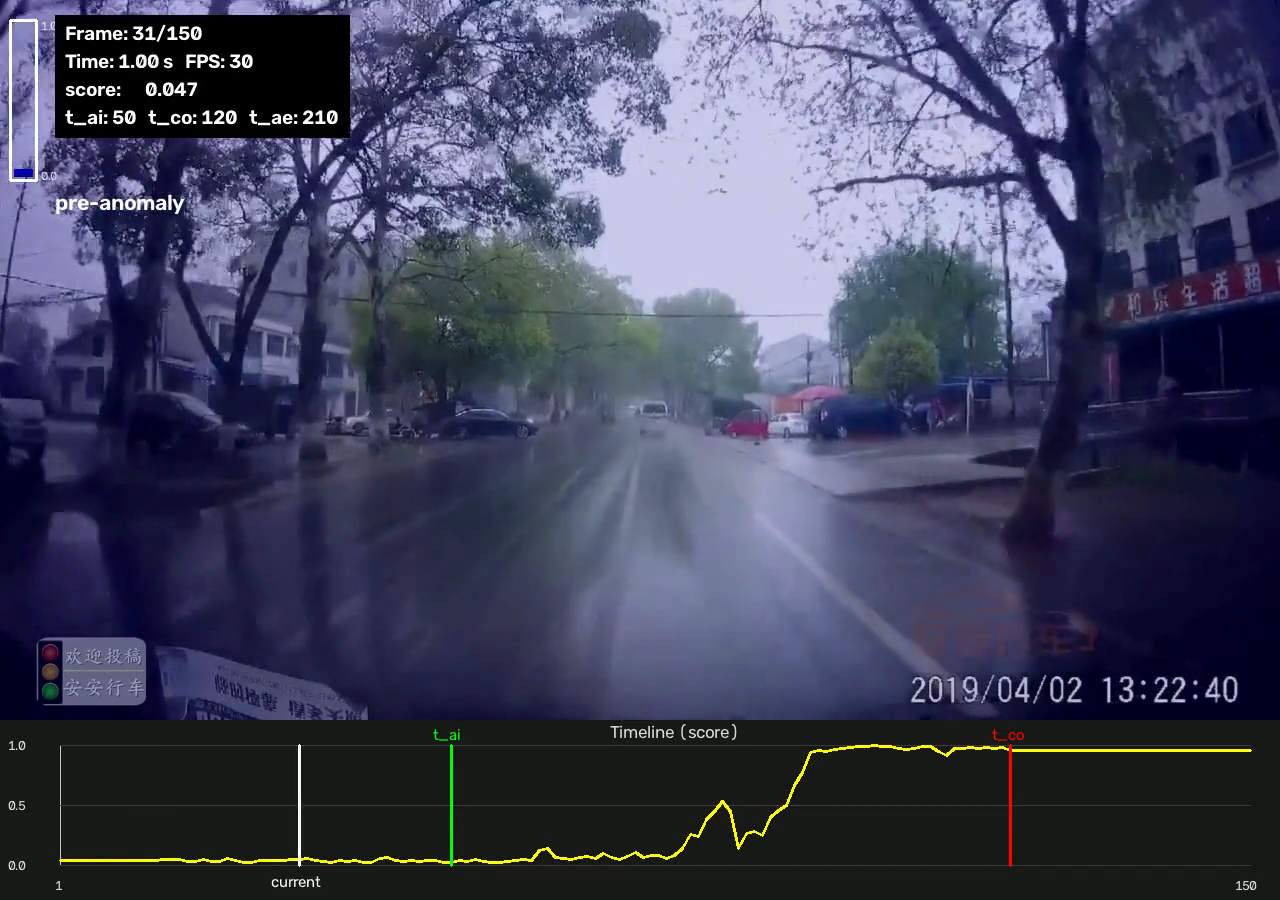}};
\node (bce43) at (1*\xgap,\bcey) {\includegraphics[width=\imgw]{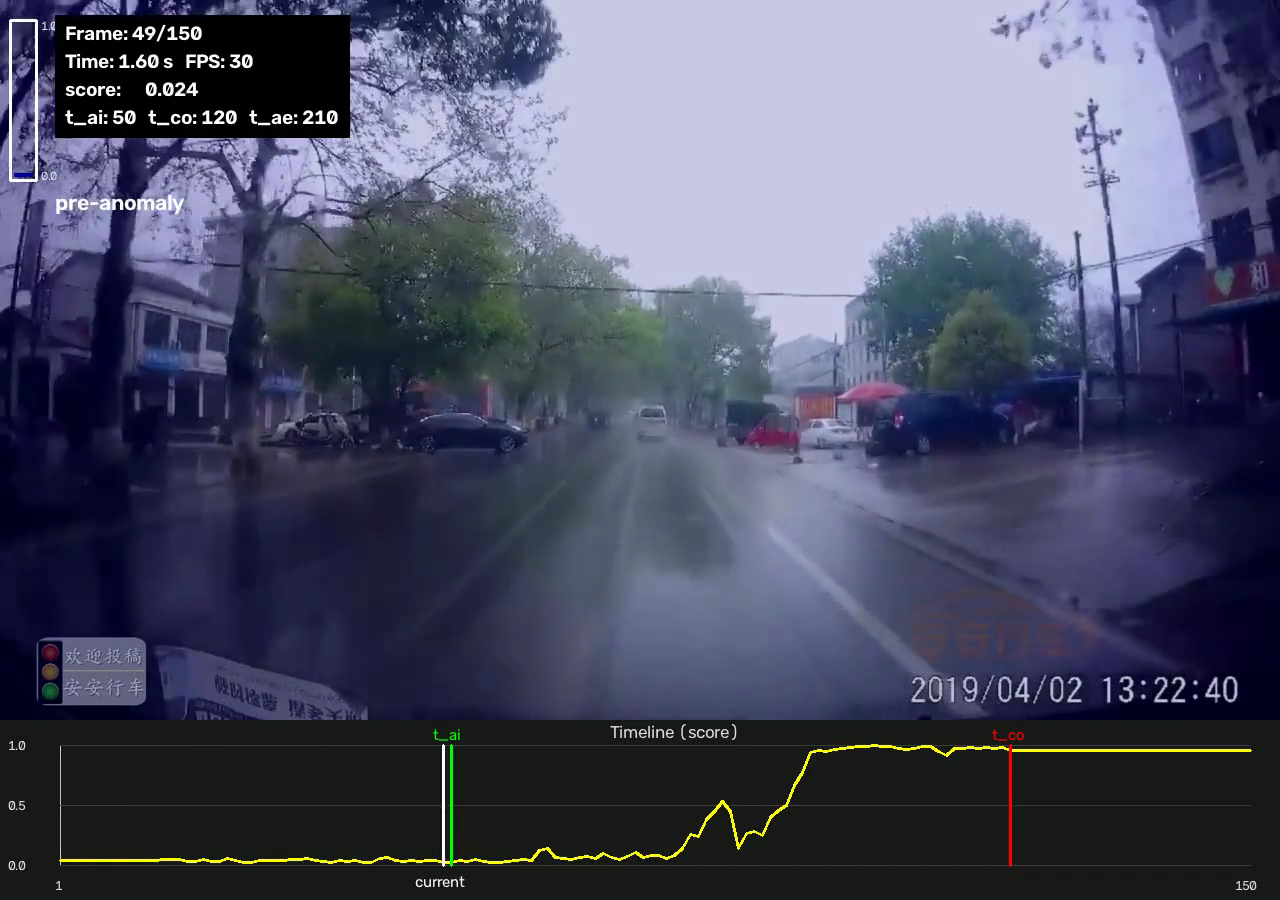}};
\node (bce57) at (2*\xgap,\bcey) {\includegraphics[width=\imgw]{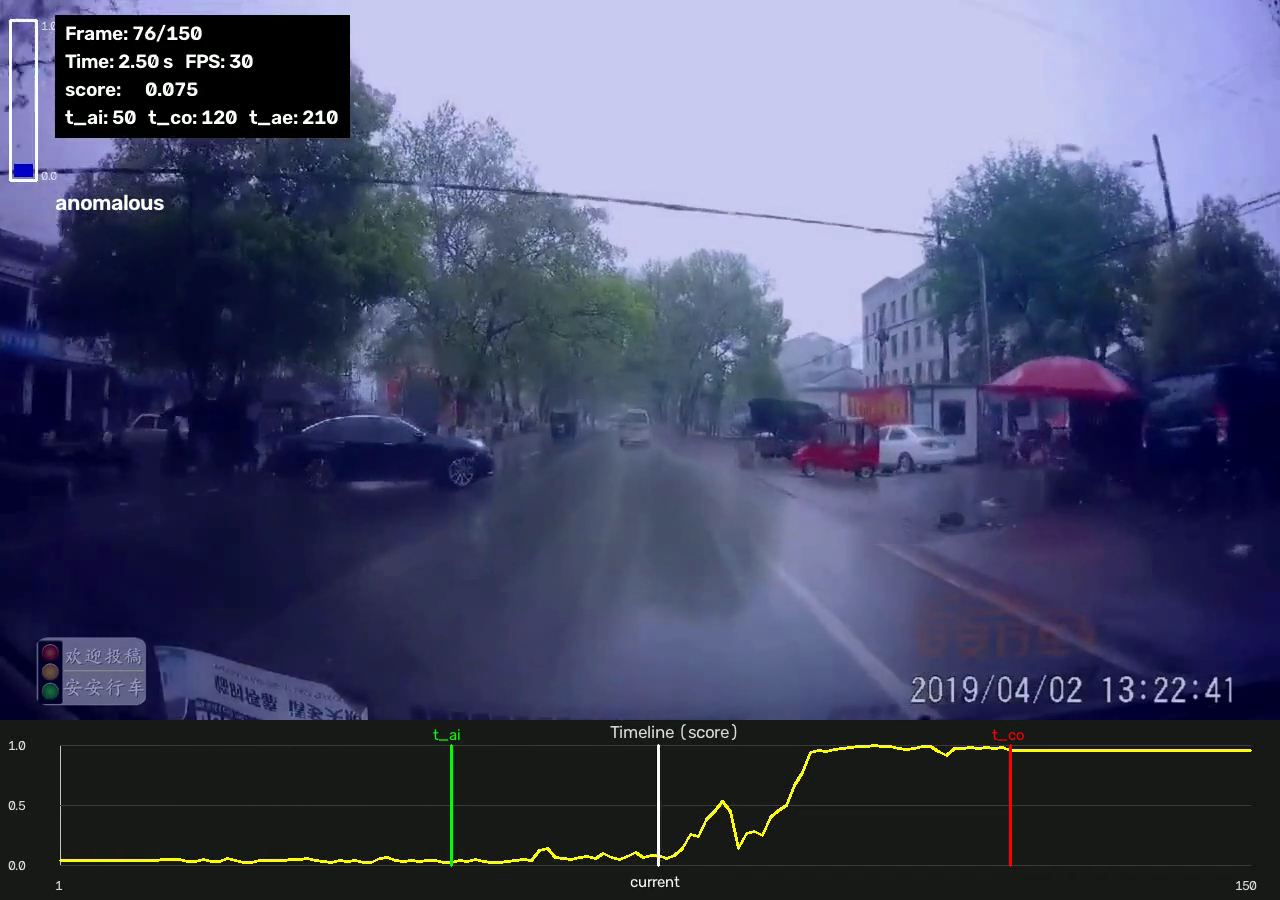}};
\node (bce76) at (3*\xgap,\bcey) {\includegraphics[width=\imgw]{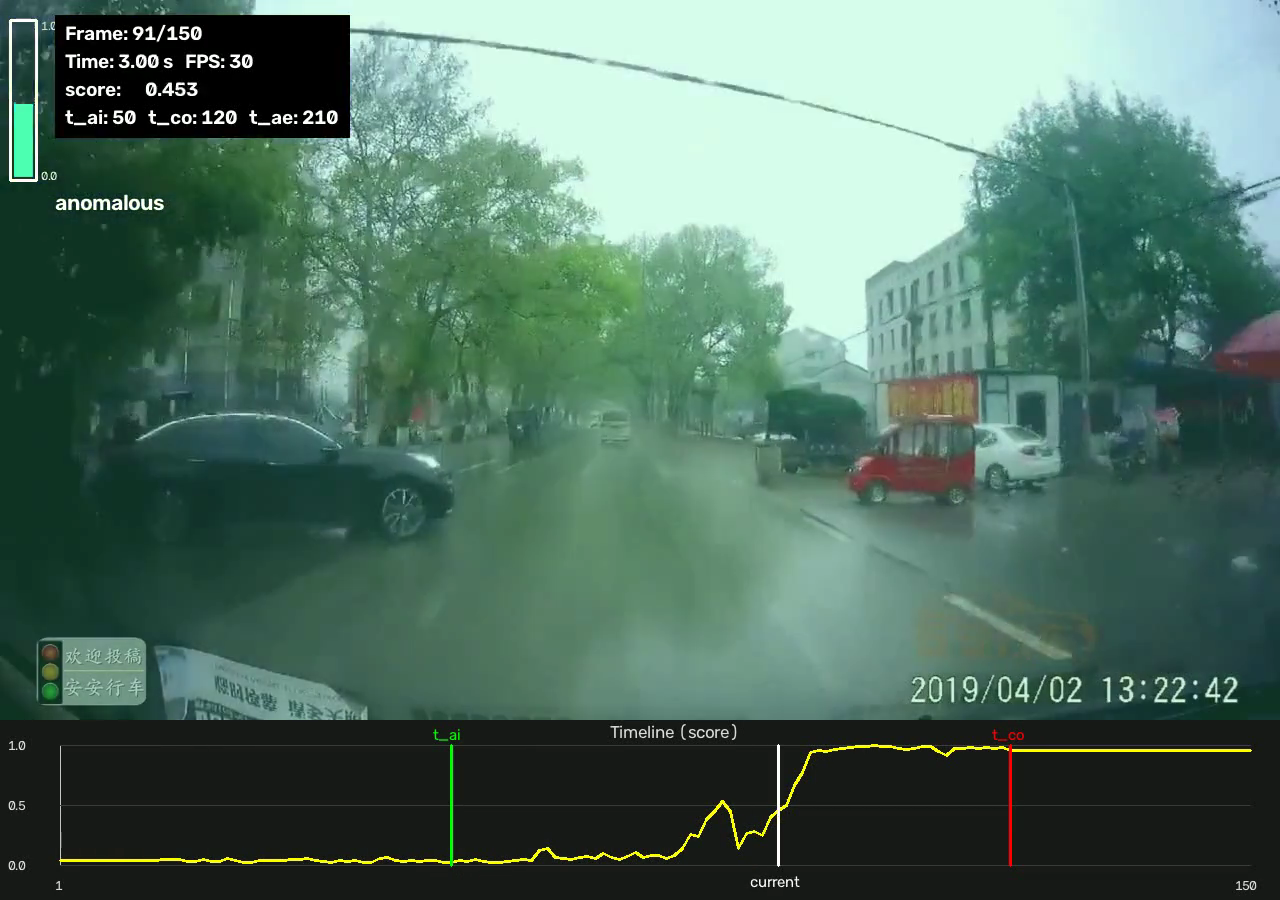}};
\node (bce97) at (4*\xgap,\bcey) {\includegraphics[width=\imgw]{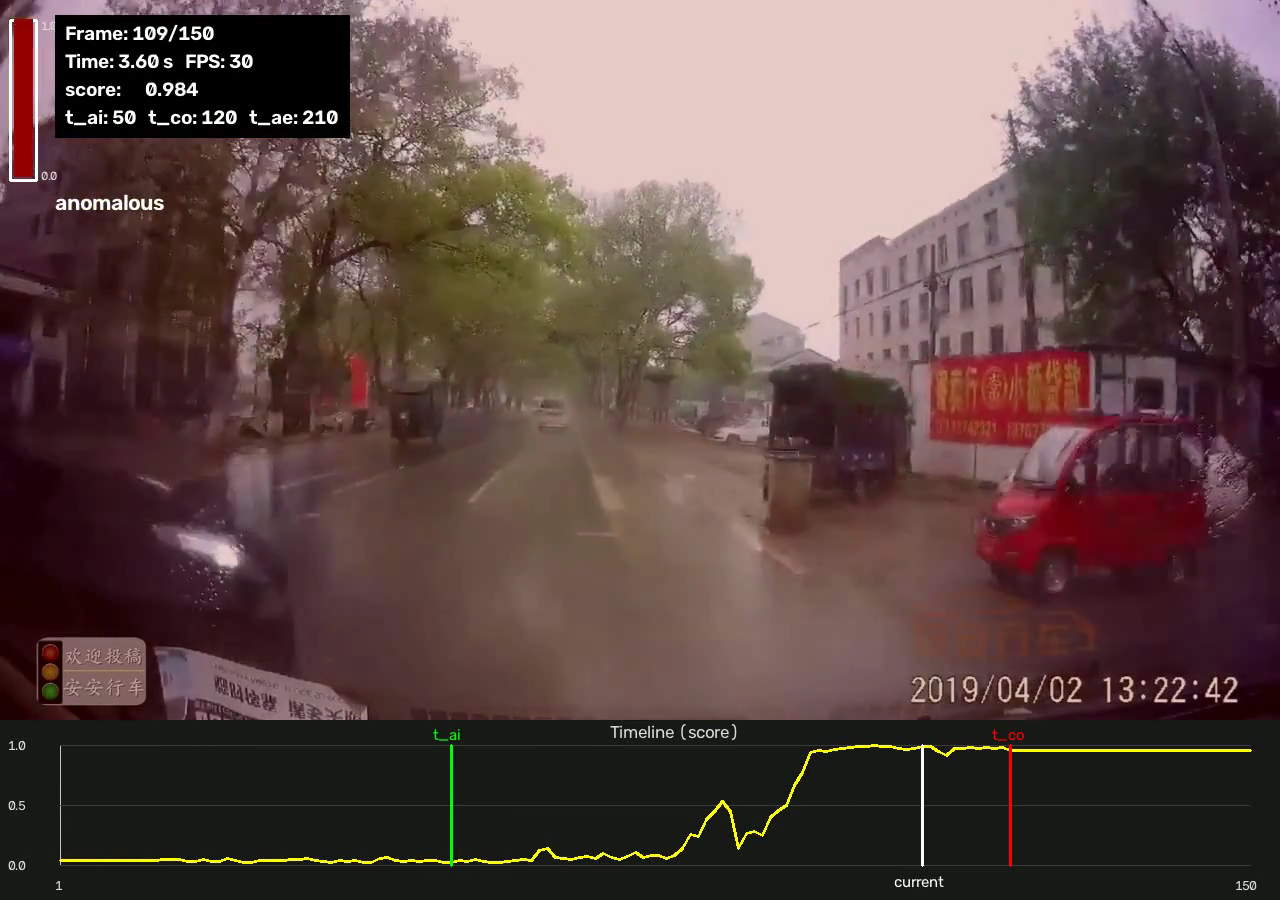}};

\node (ours16) at (0*\xgap,\oursy) {\includegraphics[width=\imgw]{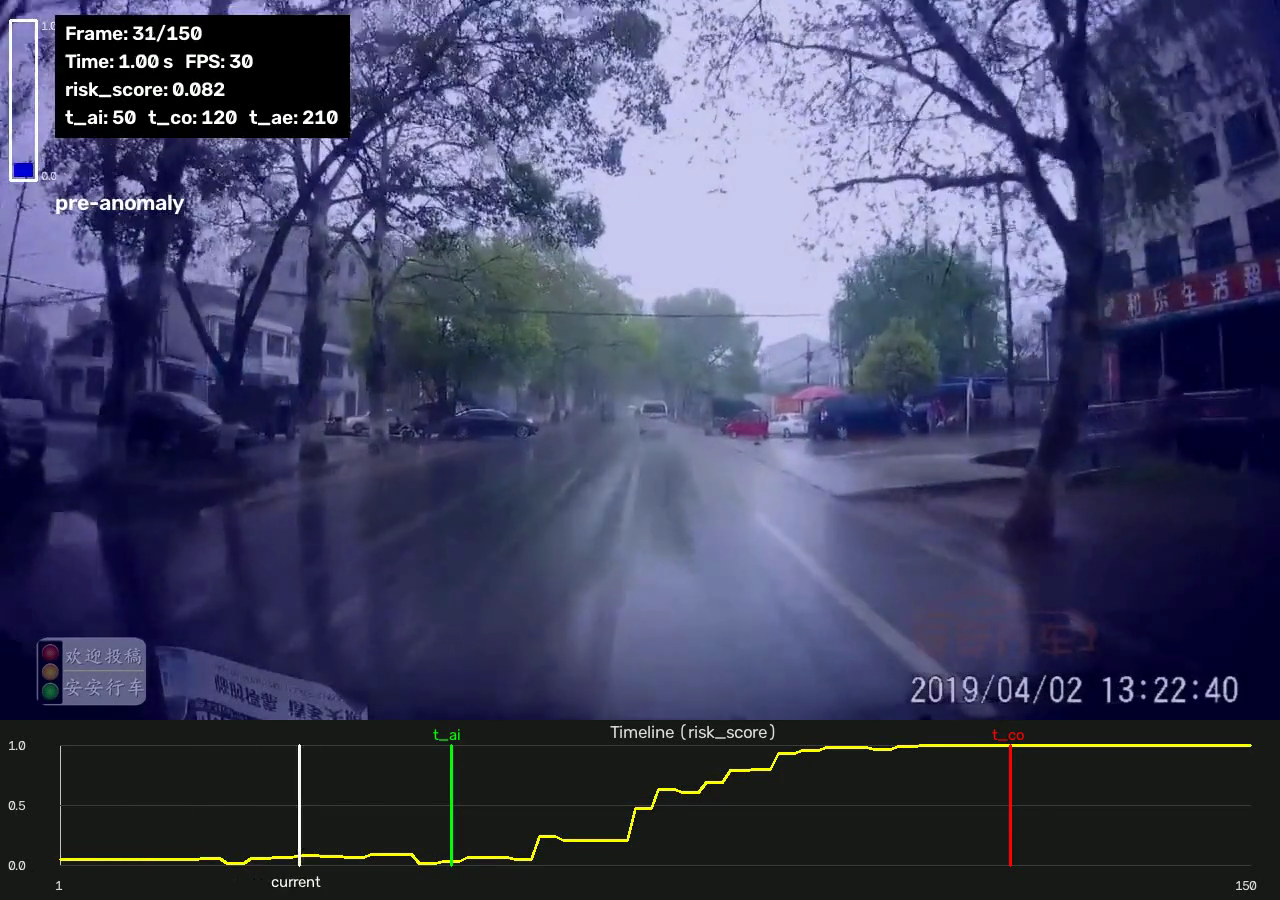}};
\node (ours43) at (1*\xgap,\oursy) {\includegraphics[width=\imgw]{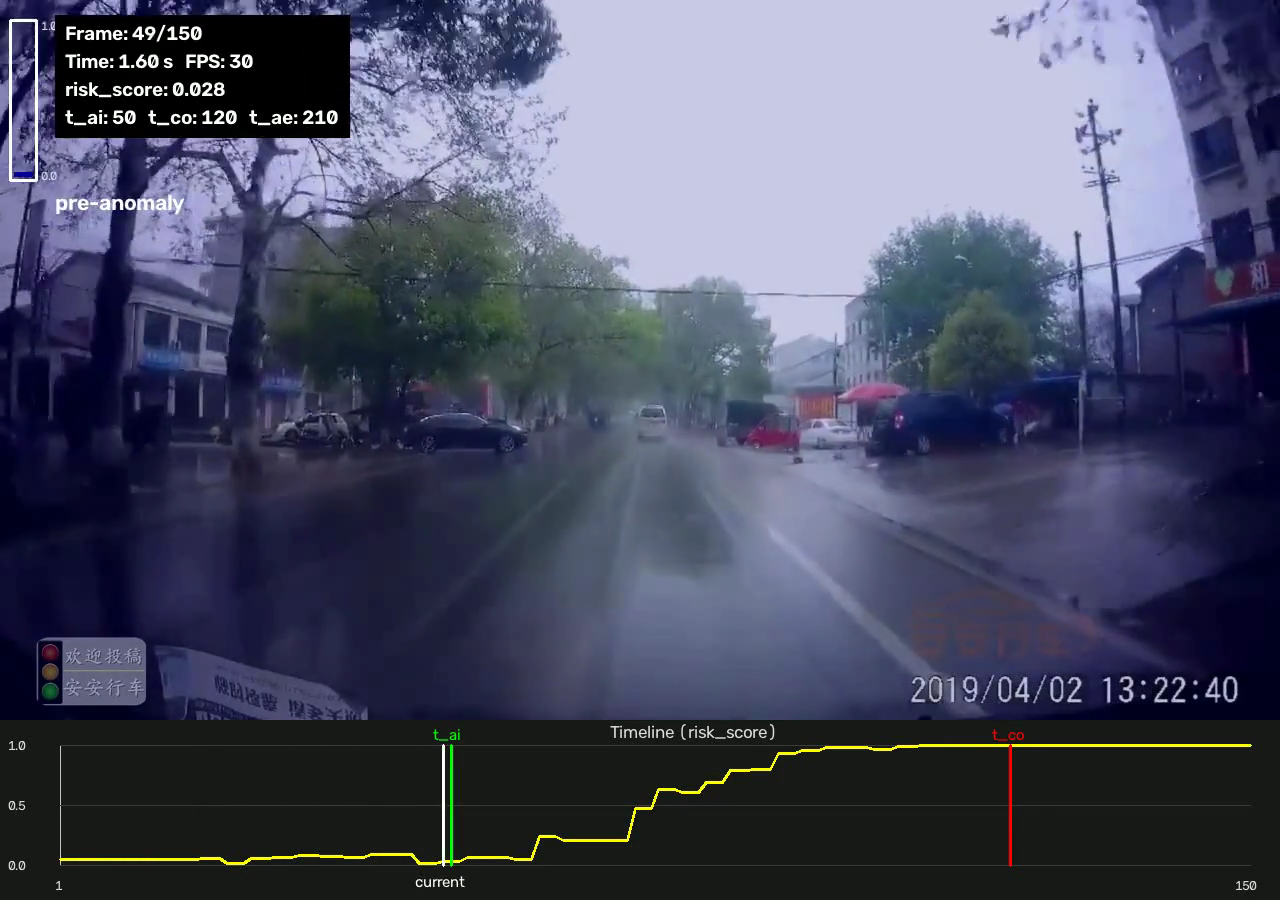}};
\node (ours57) at (2*\xgap,\oursy) {\includegraphics[width=\imgw]{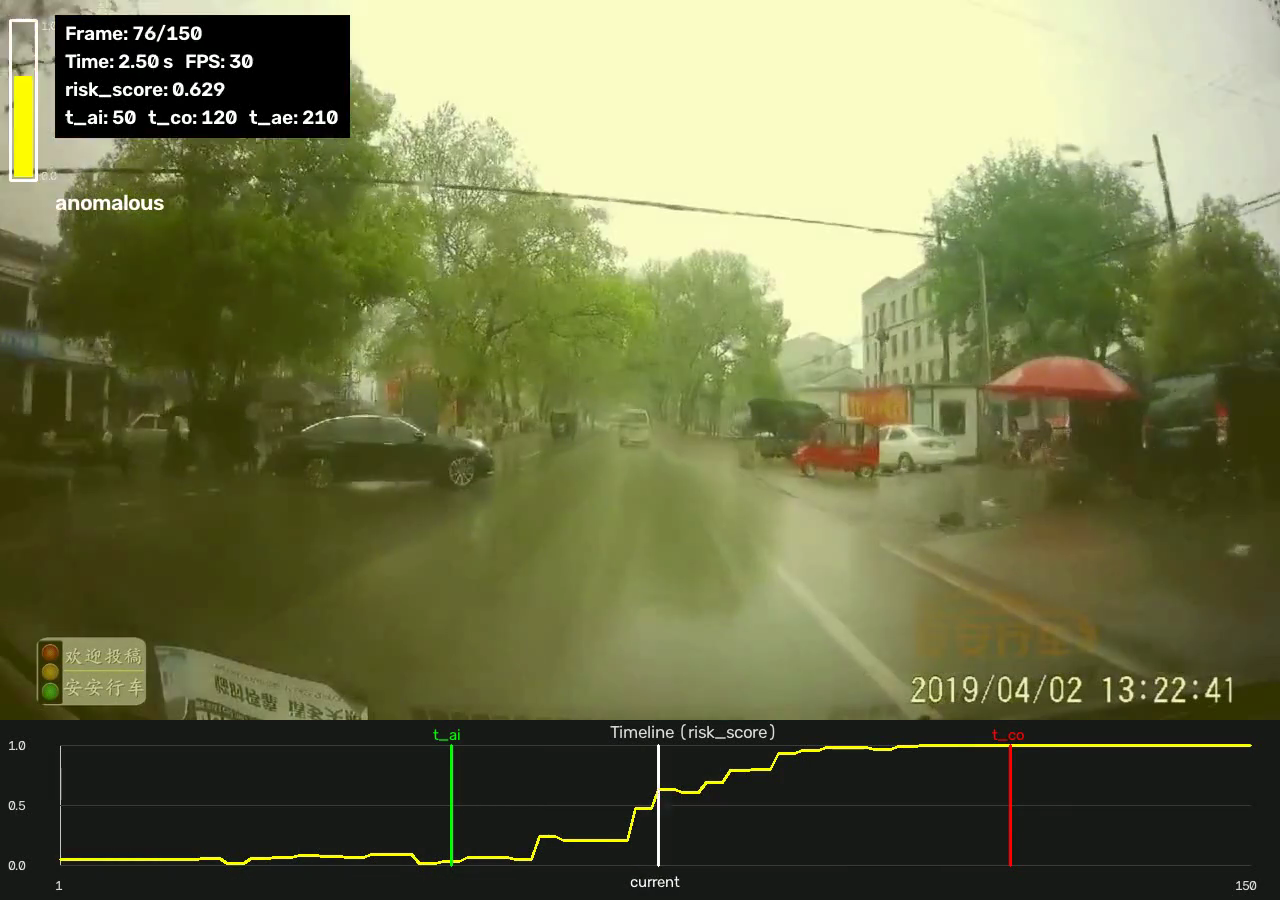}};
\node (ours76) at (3*\xgap,\oursy) {\includegraphics[width=\imgw]{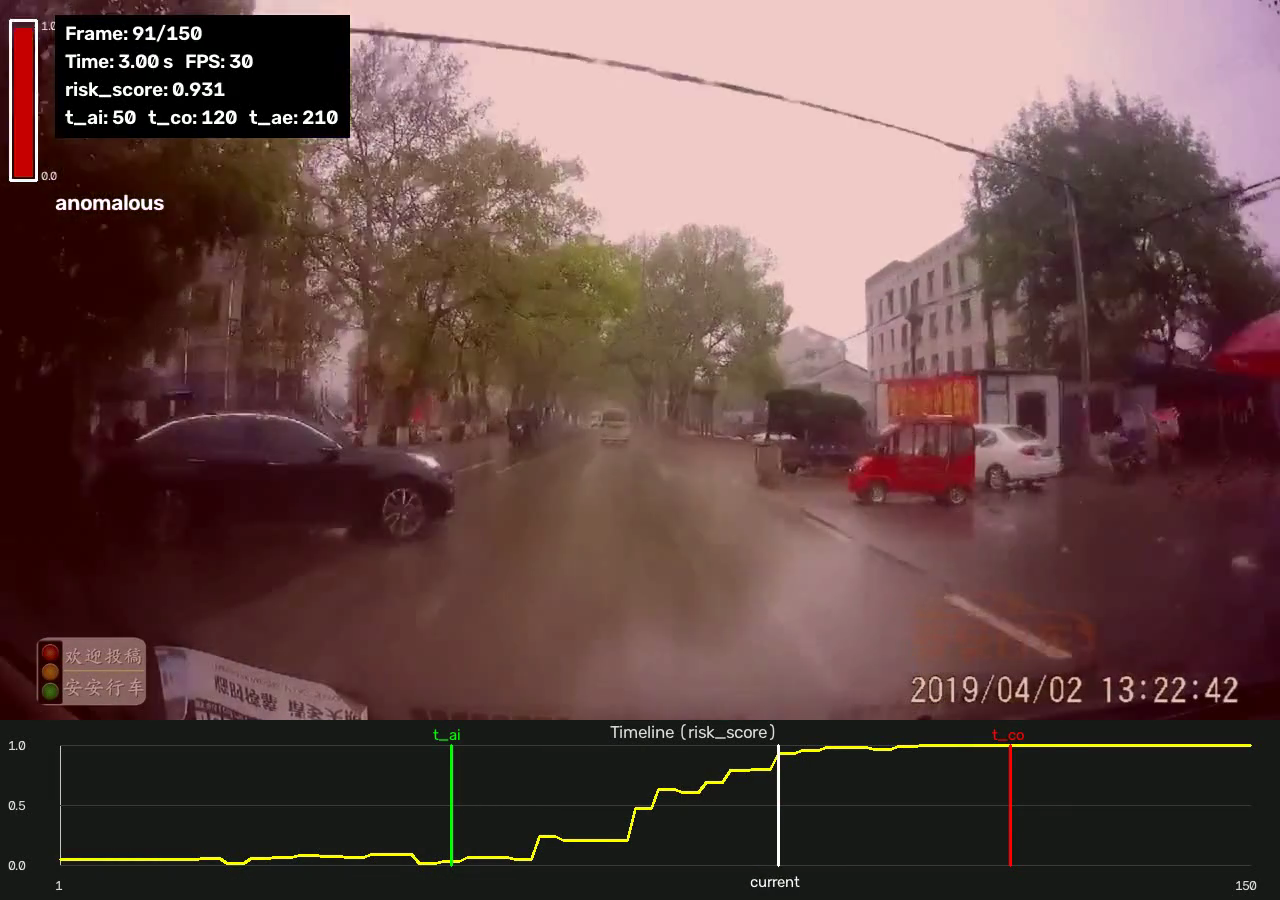}};
\node (ours97) at (4*\xgap,\oursy) {\includegraphics[width=\imgw]{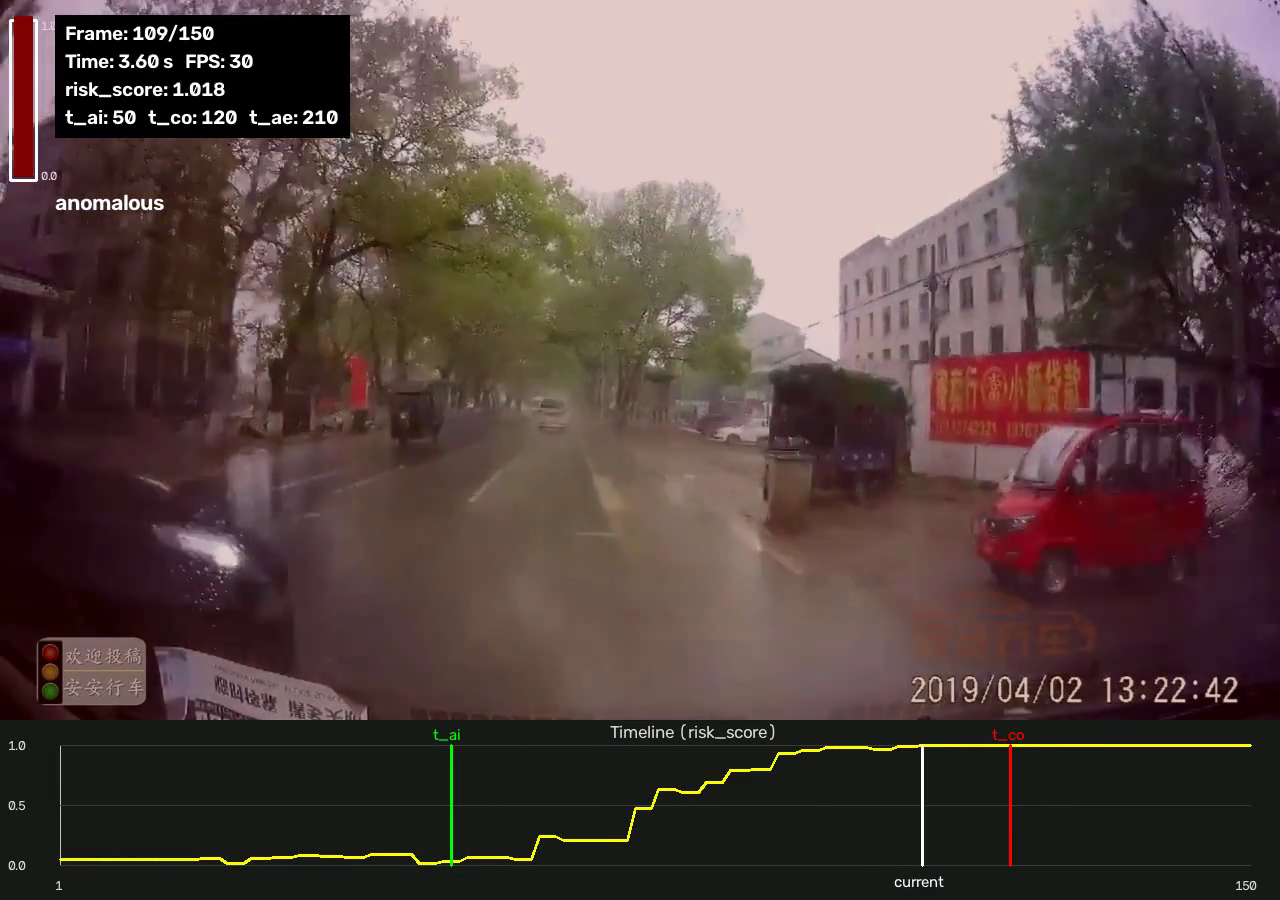}};

\begin{axis}[
    at={(-0.07\textwidth,\timeliney)},
    anchor=north west,
    width=0.98\textwidth,
    height=3.8cm,
    xmin=1, xmax=125,
    ymin=0, ymax=1.1,
    ytick={0,0.5,1.0},
    axis lines=left,
    xlabel={},
    ylabel={},
    xticklabels=\empty,
    xlabel style={yshift=-4pt},
    ylabel style={yshift=-3pt},
    tick label style={font=\small},
    grid=major,
    trim axis left,
    trim axis right,
    clip=false,
    axis line style={-{Latex[length=2mm]}},
    axis lines=left,
]

\node[anchor=west, font=\small, xshift=-1pt, yshift=8pt]
    at (axis cs:120,0) {Time (s)};

\node[anchor=south west, font=\small, xshift=-1pt, yshift=-1pt]
    at (axis cs:1,1.04) {Score};

\addplot[BrickRed, very thick, forget plot]
table[x=frame, y=preact, col sep=comma, restrict x to domain=1:120]
{\assetdir/timeline/timeline_preact_plus.csv};

\addplot[teal!80!black, very thick, forget plot]
table[x=frame, y=ours, col sep=comma, restrict x to domain=1:120]
{\assetdir/timeline/timeline_preact_plus.csv};

\addplot[green!70!black, very thick, forget plot]
coordinates {(45,0) (45,1.00)};
\node[green!70!black, font=\bfseries\small, anchor=south]
    at (axis cs:47,-0.25) {$t_{ai}$};

\addplot[red, very thick, forget plot]
coordinates {(110,0) (110,1.00)};
\node[red, font=\bfseries\small, anchor=south]
    at (axis cs:112,-0.25) {$t_{acc}$};

\addplot[only marks, mark=*, mark size=1.8pt, black, forget plot]
coordinates {
    (16,0.010)
    (43,0.010)
    (57,0.010)
    (76,0.010)
    (97,0.010)
};

\coordinate (dot16) at (axis cs:16,0.010);
\coordinate (dot43) at (axis cs:43,0.010);
\coordinate (dot57) at (axis cs:57,0.010);
\coordinate (dot76) at (axis cs:76,0.010);
\coordinate (dot97) at (axis cs:97,0.010);

\end{axis}

\draw[dashed, gray, thick, opacity=0.65, -{Latex[length=2mm]}] (dot16) -- (bce16.north);
\draw[dashed, gray, thick, opacity=0.65, -{Latex[length=2mm]}] (dot43) -- (bce43.north);
\draw[dashed, gray, thick, opacity=0.65, -{Latex[length=2mm]}] (dot57) -- (bce57.north);
\draw[dashed, gray, thick, opacity=0.65, -{Latex[length=2mm]}] (dot76) -- (bce76.north);
\draw[dashed, gray, thick, opacity=0.65, -{Latex[length=2mm]}] (dot97) -- ([xshift=-24pt]bce97.north);

\end{tikzpicture}
\caption{\textbf{\ours: From binary accident prediction to progressive risk anticipation.} Unlike the dominant paradigm of formulating accident anticipation as a binary classification of whether an accident will occur (baseline), we model risk as a temporally evolving signal that reflects \emph{when} an accident is likely to occur. By directly supervising distance-to-accident-aware risk progression, our progressively increasing risk as abnormal cues emerge. Scores are overlaid on frames as an alpha channel, with blue indicating safe and red indicating risky predictions.}
\label{fig:bce_ours_timeline}
\end{figure*}

Accidents are inherently dynamic events that unfold over time, requiring models to capture spatio-temporal dependencies and extract meaningful representations from video. Prior work has addressed this by incorporating temporal modeling through recurrent architectures~\cite{karim2022dynamic}, graph-based representations~\cite{wang2023gsc}, or visual attention cues~\cite{ryu2026mind}. 
However, many approaches retain binary accident labels as their primary supervisory signal. Although temporal weighting~\cite{Suzuki_2018_CVPR} and predictions at multiple future horizons~\cite {zhao2025accident} can incorporate proximity to an accident, binary labels alone do not specify how risk should progress within the anticipation interval. This motivates learning a continuous risk score that reflects the developing event (\cref{fig:bce_ours_timeline}).

In our previous work, PRE-ACT~\cite{preact2026hicsonmez}, we introduced progressive risk estimation for accident anticipation, motivated by the observation that visual evidence of an impending accident often becomes stronger as the event approaches. PRE-ACT supplements binary accident classification with continuous risk estimation and temporal preference learning, encouraging the model to capture both proximity to the accident and the ordering of observations along the sequence. These additional objectives improve anticipation performance. 
We also identified a limitation of conventional evaluation protocols. Metrics such as AUC, AP, and mean time-to-accident (mTTA), when computed over selected temporal windows, can overlook undesirable behavior elsewhere in the sequence, including premature high-risk predictions during normal driving. To assess this broader behavior, we introduced the \textit{Separation Score}, which rewards low scores before anomaly onset and high scores afterward.

Although continuous risk supervision improves PRE-ACT, it remains an auxiliary objective, while the final prediction is produced by a binary classification head. This leaves open whether continuous supervision alone can provide an effective anticipation model, without separate classification and preference-ranking objectives. We investigate this possibility through \ours, which directly learns and predicts a continuous collision-proximity score. Its target remains zero before a fixed anticipation horizon and increases toward the collision within that horizon. This formulation simplifies the architecture (\cref{fig:model_overview}) and removes the need to balance multiple training objectives.

We also extend the evaluation of predicted risk trajectories by complementing the Separation Score with pre-anomaly score variability and Temporal Ordering Accuracy (TOA). The former measures how much predicted risk varies before anomaly onset, while the latter measures how consistently predictions remain non-decreasing afterward. 
Together with the Separation Score, these measures assess risk levels, score variability, and temporal ordering throughout the sequence leading up to an accident.

\begin{table*}[t]
\caption{\textbf{Comparison of temporal supervision strategies.}
The methods differ in how temporal proximity to a collision enters the
training objective. \ours directly prescribes a zero-to-one continuous
target only within a fixed pre-collision horizon.}
\label{tab:supervision_comparison}

\centering
\small
\setlength{\tabcolsep}{4pt}
\renewcommand{\arraystretch}{1.15}

\begin{tabularx}{\textwidth}{
    l
    >{\raggedright\arraybackslash}p{3.0cm}
    >{\raggedright\arraybackslash}X
    >{\raggedright\arraybackslash}p{3.9cm}
}
\toprule
Method &
Supervision target &
Temporal mechanism &
Key supervision distinction \\
\midrule

Binary BCE &
Binary accident label &
No explicit ordering according to collision proximity &
No graded collision-proximity target \\

AdaLEA~\cite{Suzuki_2018_CVPR} &
Binary accident target &
Collision-distance-dependent loss weighting that adapts during training &
Positive targets receive smaller weights at earlier timestamps \\

TOP~\cite{zhao2025accident} &
Multiple binary future-occurrence targets &
Classification at a fixed set of future horizons &
Uses discrete, horizon-specific targets \\

RiskProp~\cite{zou2026riskprop} &
Sparse binary anchors + BCE &
Future-frame propagation and monotonic regularization &
Intermediate risk values are learned rather than directly prescribed \\

TAP~\cite{zhong2025early} &
Continuous soft anomaly targets &
Direct anomaly-score regression across accident videos &
Soft targets extend to early frames of accident videos \\

PRE-ACT~\cite{preact2026hicsonmez} &
Continuous risk score + BCE &
Binary accident and continuous risk score supervision &
Combination of continuous and binary labels  \\

\textbf{\ours} &
\textbf{Continuous collision-proximity target} &
\textbf{Direct regression of normalized proximity to the collision} &
\textbf{Exactly zero for $t<t_h$; progressive only for
$t_h\leq t\leq t_{\mathrm{acc}}$} \\

\bottomrule
\end{tabularx}
\end{table*}

Collecting diverse accident videos is difficult as critical events are rare in natural driving, and annotating anomaly onset and collision times requires substantial effort. These challenges limit the availability of labeled data for new driving settings, motivating \textit{pretraining on large-scale accident datasets} when possible to learn transferable risk representations. Our experiments show that pretraining on CAP improves downstream performance after fine-tuning on target datasets. Models pretrained on CAP also achieve competitive zero-shot results on other datasets without target-specific training. These findings highlight the value of accident-specific pretraining when target annotations are scarce or unavailable and encourage future work to report cross-dataset zero-shot performance alongside within-dataset results.

Our method, \ours, advances the current state of the art method PRE-ACT on commonly used accident anticipation datasets, including the CAP and DADA subsets of MM-AU~\cite{fang2024abductive}. It improves mAUC\(^{0.1}\) by 2.0 points on CAP and 4.5 points on DADA, achieves a 3.2-point improvement in mAP on DAD~\cite{chan2016anticipating}, and surpasses the winner of the Nexar challenge~\cite{moura2025nexar} by more than 3 mAP, and PRE-ACT by 11.0 points on mAUC\(^{0.1}\).

This paper extends our previous work in three main directions. \textbf{(i)} We develop \ours, a direct risk-regression model that removes the binary classification and preference-ranking objectives of PRE-ACT and uses continuous collision-proximity supervision as its sole training objective. \textbf{(ii)} We broaden the evaluation of risk trajectories by complementing the Separation Score with pre-anomaly score variability and introducing Temporal Ordering Accuracy to assess temporal ordering after anomaly onset. \textbf{(iii)} We demonstrate the benefits of pretraining on a large-scale accident dataset through experiments on multiple target datasets, and further assess cross-dataset generalization via zero-shot evaluation.

\section{Related work}

\boldparagraph{Accident anticipation}
Accident anticipation from videos has been framed as an online video classification or anomaly detection problem. Early approaches relied on RNNs and temporal attention mechanisms to process sequential frames, predicting the likelihood of an accident~\cite{zeng2017agentcentricriskassessmentaccident, Suzuki_2018_CVPR, bao2020uncertainty, fatima2021global, karim2022dynamic, song2024dynamic}.

To capture the dynamic interactions that cause accidents, subsequent research~\cite{mahmood2023new,song2025real,patera2024spatio,li2025dual} has focused heavily on spatiotemporal representation learning for accident anticipation. Graph-based methods, such as GSC by \cite{wang2023gsc} and Graph by \cite{Thakur_2024_WACV}, explicitly model the dynamic interactions between the ego-vehicle and surrounding agents using dynamically updated adjacency matrices. Other works have enriched the input space, for example, by adding 3D information from monocular depth~\cite{liao2024real}.
Additionally, recent methods CAP~\cite{fang2022cognitive}, CRASH~\cite{liao2024crash}, and Mind-the-Gap~\cite{ryu2026mind} integrate human-inspired cognitive text descriptions or visual attention 
to boost performance. The underlying learning paradigm in these works generally remains frame-level binary risk scoring.

Recognizing the limitations of static, single-step anomaly scores, recent work has moved toward explicit temporal and future modeling. TOP~\cite{zhao2025accident}  predicts accident probabilities at multiple future timestamps by outputting discrete classification logits for a fixed set of future frames. While this multi-horizon formulation improves anticipation performance and reduces false alarms, it still treats future accident occurrence as a binary target. RiskProp by \cite{zou2026riskprop} further introduces a future-frame regularization loss to encourage non-decreasing risk predictions over time. However, this objective is insufficient on its own, as assigning the same risk score to every frame trivially minimizes the regularization loss. Hence, RiskProp relies on BCE supervision to anchor the predictions. 
TAP by \cite{zhong2025early} also adopts soft risk targets, assigning increasing scores throughout accident videos, including early frames far from the crash. Thus, its targets primarily distinguish accident from non-accident videos rather than explicitly modeling the emergence of pre-crash risk.

PRE-ACT~\cite{preact2026hicsonmez} supervises a progressive soft target in combination with binary accident classification and preference losses. The model uses the outputs of the accident classification head as the final risk score, reducing the soft target to an auxiliary component.  
Although these methods incorporate temporal structure, they do so through adaptive loss weighting, discrete future-occurrence labels, indirect risk propagation, or soft targets spanning the accident video. In contrast, \ours directly regresses a collision-anchored target that is exactly zero before a fixed horizon and increases continuously only within that horizon.

These prior methods incorporate temporal proximity to a collision, but they differ in whether proximity modifies the loss weight, the prediction space, or the supervision target itself. \cref{tab:supervision_comparison} summarizes these differences independently of the underlying architecture.


\def\framew{1.5cm}
\def\frameh{1.0cm} 
\definecolor{digreen}{RGB}{225, 213, 231} 
\definecolor{dipink}{RGB}{248, 206, 204} 

\def\framepos{1.5}

\begin{figure*}[t]
\centering
\begin{tikzpicture}[
    font=\small,
    frame/.style={draw, thick, minimum width=0.72cm, minimum height=0.72cm},
    backbone/.style={draw, thick, trapezium, trapezium left angle=75, trapezium right angle=75,
        minimum width=2.2cm, minimum height=1.45cm, align=center},
head/.style={
    draw,
    thick,
    rounded corners=2pt,
    minimum width=1.7cm,
    minimum height=0.9cm,
    align=center,
    fill=orange!10
},
    arrow/.style={-{Latex[length=2.2mm]}, thick},
    redarrow/.style={-{Latex[length=2.2mm]}, very thick, red!75!black},
    greenarrow/.style={-{Latex[length=2.2mm]}, very thick, teal!80!black},
]

\draw[-{Latex[length=4mm]}, very thick] (-6.8,3.0) -- (6.8,3.0)
    node[above left=3pt] {Time};

\coordinate (timeStart) at (-6.8,3.0);
\coordinate (timeEnd)   at (6.8,3.0);
\coordinate (thiMark)   at (-2.25,3.0);
\coordinate (tcoMark)   at (5.60,3.0);


\draw[thick] (thiMark) -- ++(0,0.15);
\node[above=2pt] at (thiMark) {$t_h$};

\draw[thick] (tcoMark) -- ++(0,0.15);
\node[above=2pt] at (tcoMark) {$t_{acc}$};

\shade[left color=red!10, right color=red!100, opacity=0.85]
  ([yshift=-0.25cm]thiMark) rectangle ([yshift=-0.65cm]tcoMark);
\node[font=\scriptsize, anchor=south] 
  at ($(thiMark)!0.5!(tcoMark)+(0,-0.65)$) {Critical Zone};

\shade[left color=green!80, right color=green!80, opacity=0.65]
  ([yshift=-0.25cm]timeStart) rectangle ([yshift=-0.65cm]thiMark);
\node[font=\scriptsize, anchor=south] 
  at ($(timeStart)!0.5!(thiMark)+(0,-0.65)$) {Safe Zone};



\node[inner sep=0pt, draw, thick] (c10) at (-6.0,\framepos) {\includegraphics[width=\framew,height=\frameh]{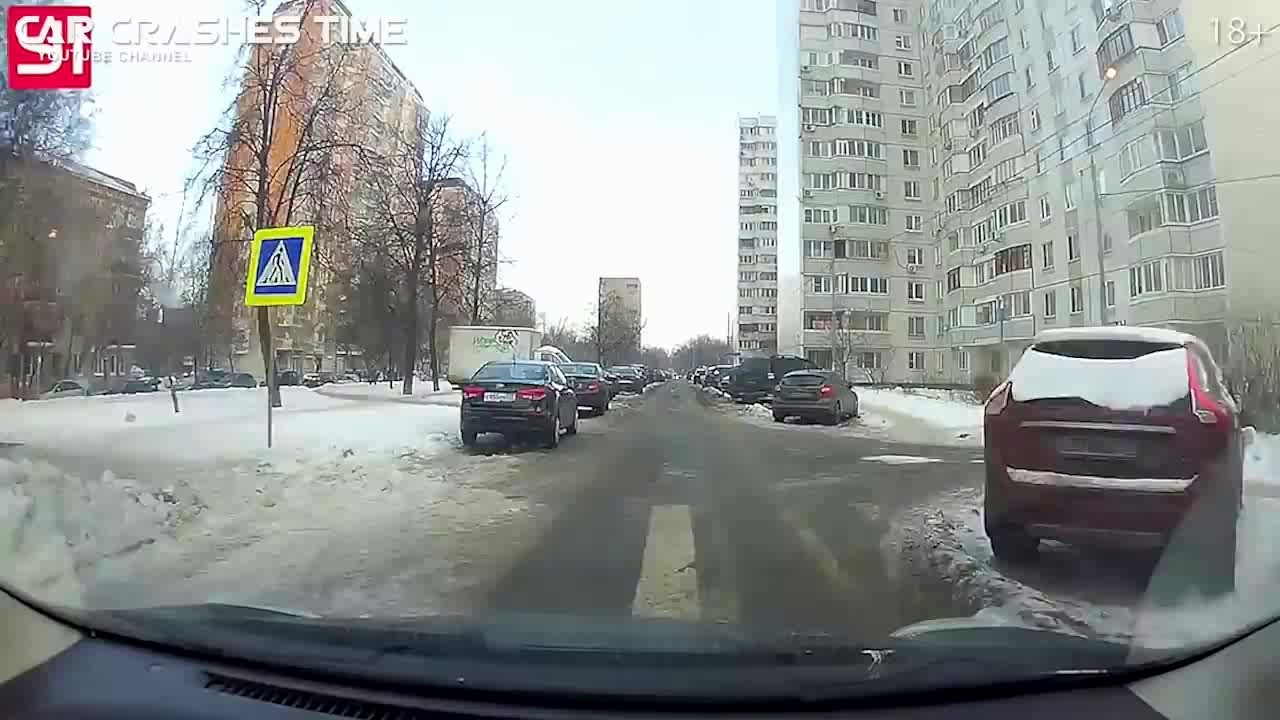}};

\node at (-5.0,\framepos) {$\cdots$};

\node[inner sep=0pt, draw, thick] (c14) at (-4.0,\framepos) {\includegraphics[width=\framew,height=\frameh]{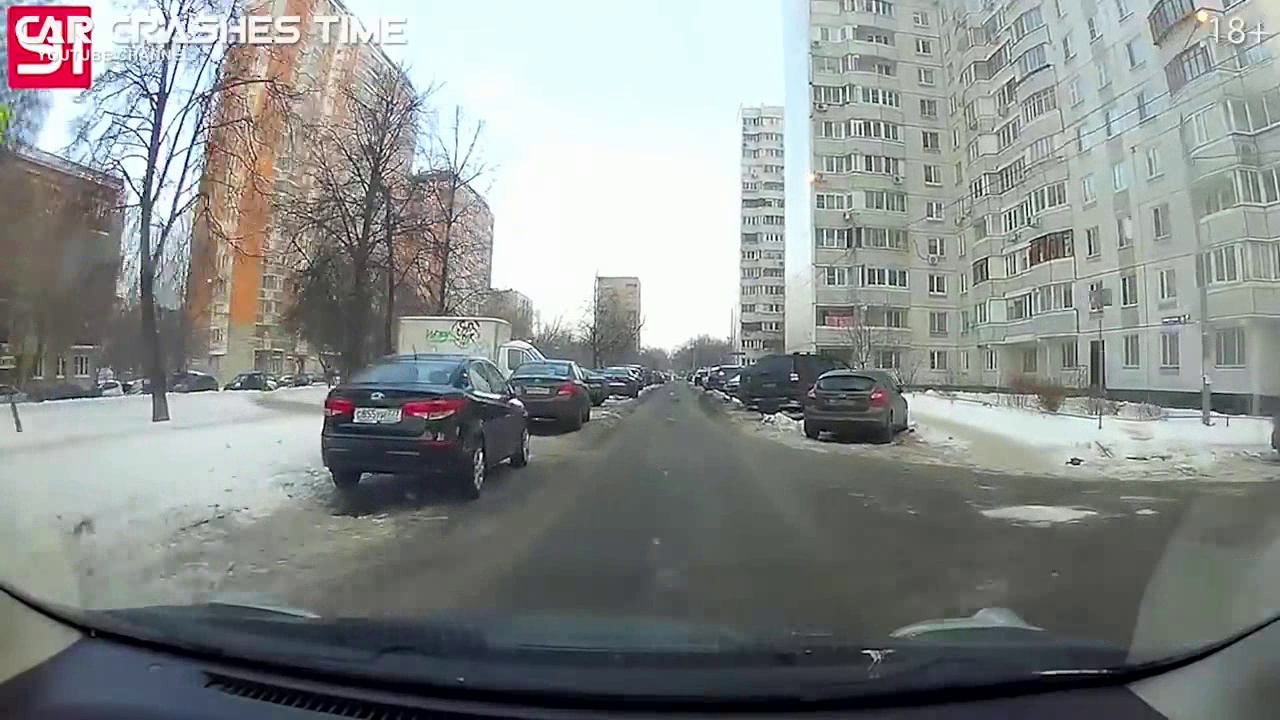}};

\coordinate (c1BraceLeft)  at ($(c10.south west)+(0,-0.3)$);
\coordinate (c1BraceRight) at ($(c14.south east)+(0,-0.3)$);
\coordinate (c1brace) at ($(c1BraceLeft)!0.5!(c1BraceRight)$);

\draw[decorate, decoration={brace, mirror, amplitude=5pt}]
    ($(c10.south west)+(0,-0.08)$) -- ($(c14.south east)+(0,-0.08)$)
    coordinate[midway] (c1brace);

\node[fill=white, inner sep=1pt] at ($(c1brace)+(0,-0.45)$)
  {{clip}$_1$};

\node at (-2.75,\framepos) {$\cdots$$\cdots$};

\node[inner sep=0pt, draw, thick] (c20) at (-1.5,\framepos) {\includegraphics[width=\framew,height=\frameh]{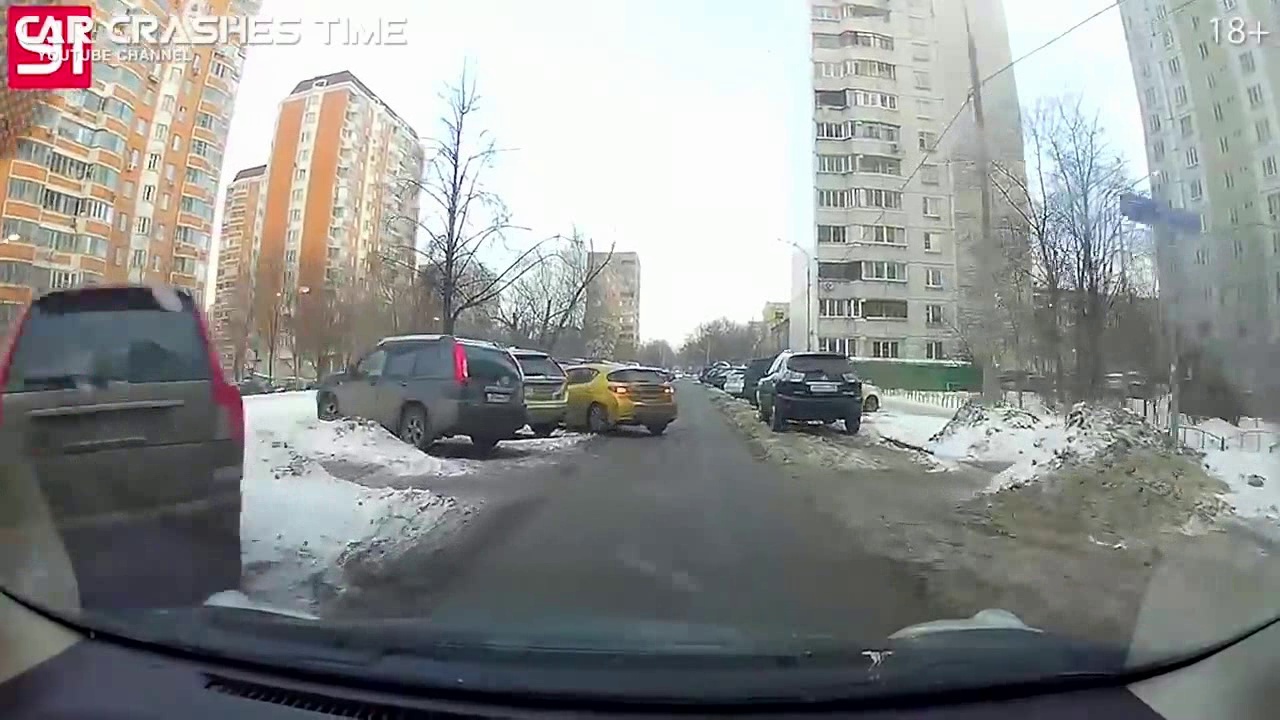}};

\node at (-0.5,\framepos) {$\cdots$};

\node[inner sep=0pt, draw, thick] (c24) at (0.5,\framepos) {\includegraphics[width=\framew,height=\frameh]{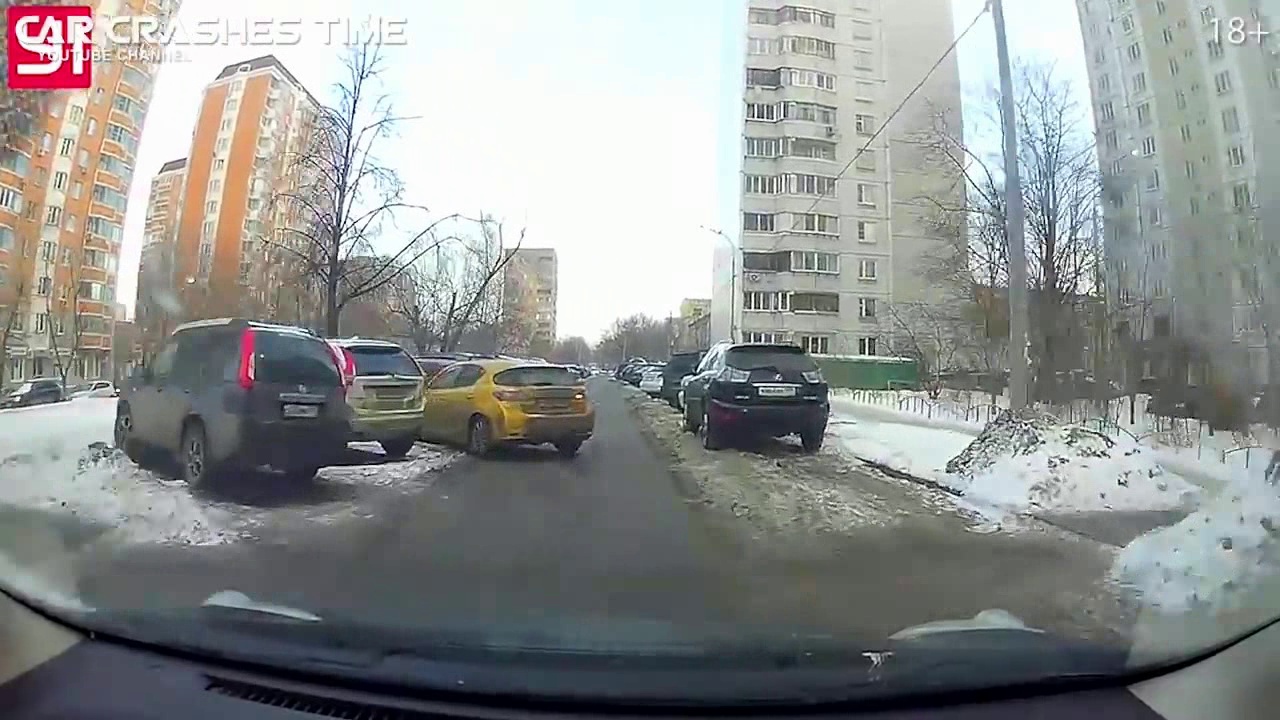}};

\coordinate (c2BraceLeft)  at ($(c20.south west)+(0,-0.3)$);
\coordinate (c2BraceRight) at ($(c24.south east)+(0,-0.3)$);
\coordinate (c2brace) at ($(c2BraceLeft)!0.5!(c2BraceRight)$);

\draw[decorate, decoration={brace, mirror, amplitude=5pt}]
    ($(c20.south west)+(0,-0.08)$) -- ($(c24.south east)+(0,-0.08)$)
    coordinate[midway] (c2brace);

\node[fill=white, inner sep=1pt] at ($(c2brace)+(0,-0.45)$)
  {{clip}$_i$};

\node at (1.72,\framepos) {$\cdots$$\cdots$};

\node[inner sep=0pt, draw, thick] (c30) at (2.85,\framepos) {\includegraphics[width=\framew,height=\frameh]{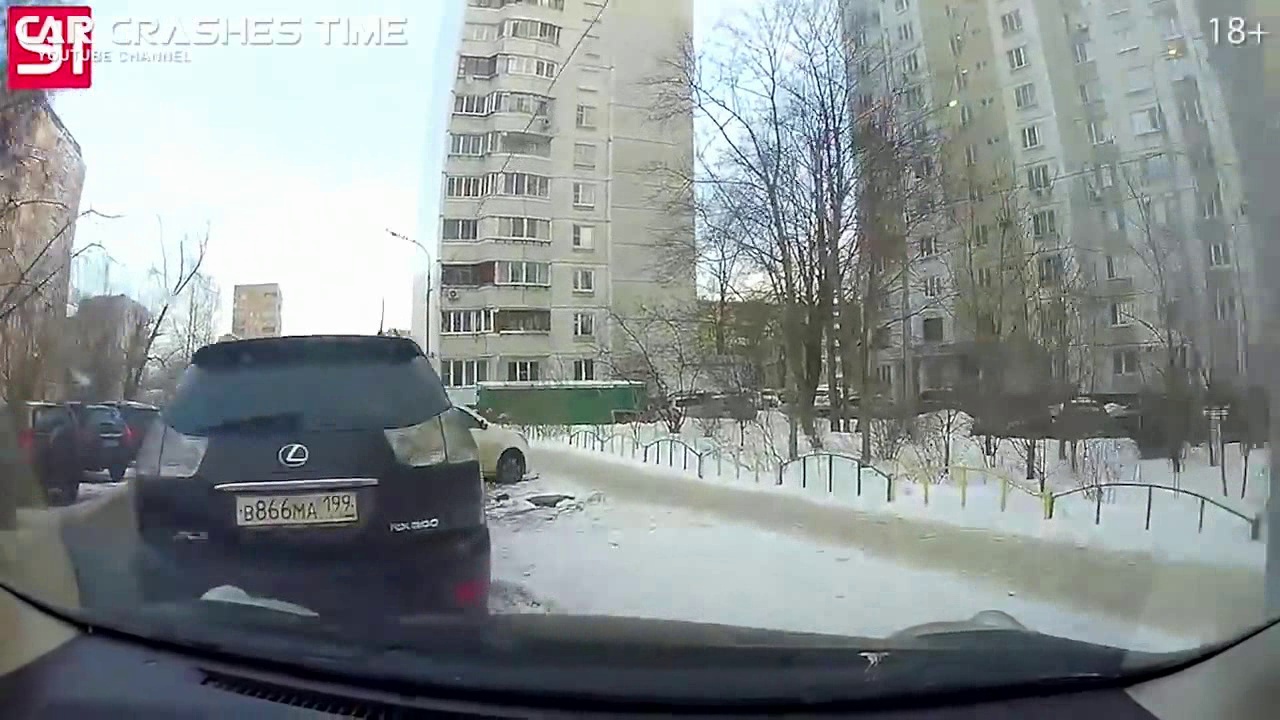}};

\node at (3.85,\framepos) {$\cdots$};

\node[inner sep=0pt, draw, thick] (c34) at (4.85,\framepos) {\includegraphics[width=\framew,height=\frameh]{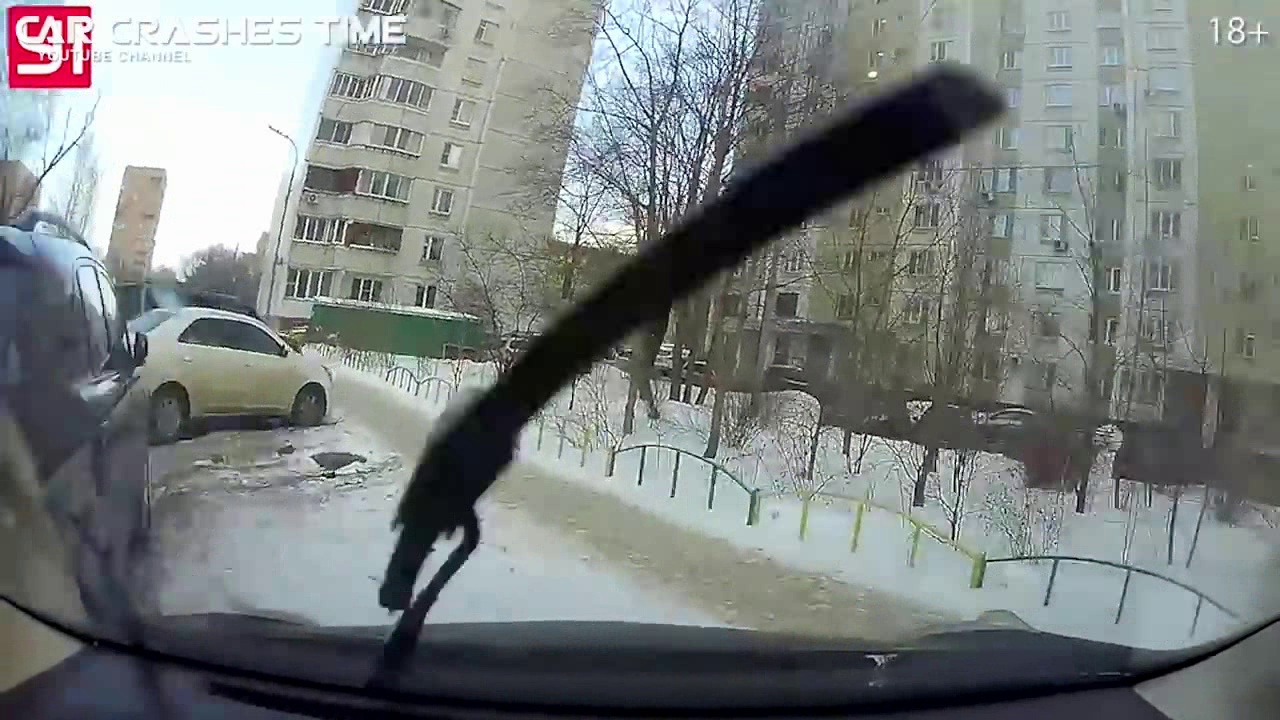}};

\coordinate (c3BraceLeft)  at ($(c30.south west)+(0,-0.3)$);
\coordinate (c3BraceRight) at ($(c34.south east)+(0,-0.3)$);
\coordinate (c3brace) at ($(c3BraceLeft)!0.5!(c3BraceRight)$);

\draw[decorate, decoration={brace, mirror, amplitude=5pt}]
    ($(c30.south west)+(0,-0.08)$) -- ($(c34.south east)+(0,-0.08)$)
    coordinate[midway] (c3brace);

\node[fill=white, inner sep=1pt] at ($(c3brace)+(0,-0.45)$)
  {{clip}$_j$};




\node[inner sep=0pt, draw, thick] (s0) at (-6.0,-1.00)
    {\includegraphics[width=\framew,height=\frameh]{figures/model_images/000051.jpg}};

\node[inner sep=0pt, draw, thick] (s1) at ($(s0)+(0.16,0.12)$)
    {\includegraphics[width=\framew,height=\frameh]{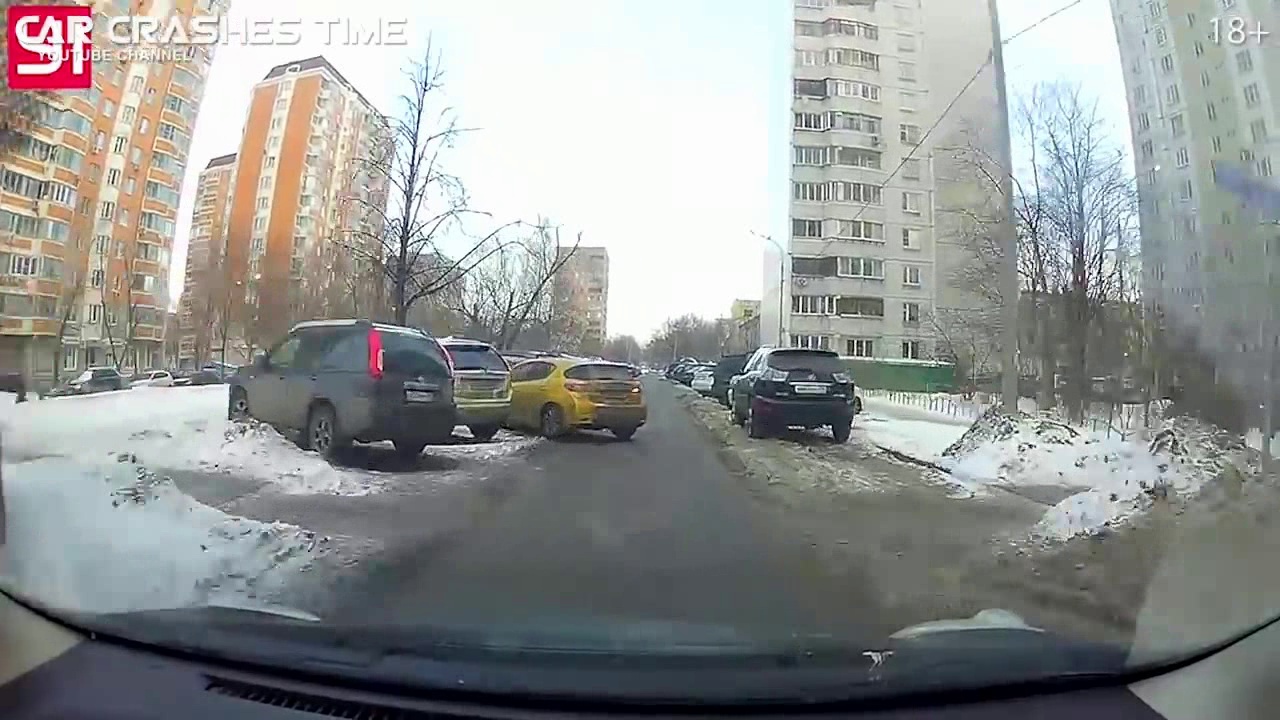}};

\node[inner sep=0pt, draw, thick] (s2) at ($(s0)+(0.32,0.24)$)
    {\includegraphics[width=\framew,height=\frameh]{figures/model_images/000055.jpg}};

\node[below=0.18cm of s2] {clip$_i$};






\node[
    draw,
    thick,
    rounded corners=3pt,
    minimum width=2.4cm,
    minimum height=1.25cm,
    align=center,
    fill=SpringGreen!10
] (fm) at (-2.9,-1.0) {Video\\Foundation\\Model};


\node[
    draw,
    thick,
    rounded corners=3pt,
    minimum width=1.65cm,
    minimum height=0.65cm,
    align=center,
    fill=orange!10
] (prog) at (0.0,-1.0) {Progress \\ Head};


\draw[-{Latex[length=2.2mm]}, thick]
    ($(s2.east)+(0,-0.25)$) -- ($(fm.west)+(0,0.0)$);



\draw[-{Latex[length=2.2mm]}, thick]
    (fm.east) -- (prog.west);







\node[right=0.15cm of prog, inner sep=0pt] (riskmap) {
\begin{tikzpicture}[baseline=(current bounding box.center)]
    \shade[left color=green!80, right color=red!90]
        (0,0) rectangle (2.45,0.55);


    \node (risk) at (0.6,0.275) {risk score};

    \node[
        right=19pt of risk,
        inner sep=1pt,
    ] (qmark) {$\hat{r}_t$};
\end{tikzpicture}
};

\node[draw, rounded corners=2pt, fill=orange!10, inner sep=3pt] (headarch) at (5.7,-1.1) {
\begin{tikzpicture}[
    layer/.style={draw, rounded corners=1pt, minimum width=1.8cm,
                  minimum height=0.35cm, font=\scriptsize, fill=white},
    arr/.style={-{Latex[length=1.5mm]}, thin}
]
\node[layer] (l1) {LayerNorm};
\node[layer, below=0.08cm of l1] (l2) {Linear $d{\to}d$};
\node[layer, below=0.08cm of l2] (l3) {GELU};
\node[layer, below=0.08cm of l3] (l4) {Dropout};
\node[layer, below=0.08cm of l4] (l5) {Linear $d{\to}1$};

\draw[arr] (l1) -- (l2);
\draw[arr] (l2) -- (l3);
\draw[arr] (l3) -- (l4);
\draw[arr] (l4) -- (l5);
\end{tikzpicture}
};

\node[
    below=4pt of headarch,
    inner sep=1pt
] (headinfo) {\shortstack{Head  Architecture}};

\end{tikzpicture}
\vspace{2mm}
\caption{\textbf{Overview}.
We define the period before the horizon frame $t_h$ as the safe zone, and the interval from $t_h$ to the accident time $t_{\text{acc}}$ as the critical zone with progressively increasing risk. During training, we extract spatio-temporal features using a video foundation model. Based on these features, the model assigns a continuous risk score. 
}
\label{fig:model_overview}
\end{figure*}

\boldparagraph{Progress estimation}
Prior works initially captured task progress through embedding-based visual representations~\cite{ma2023vipuniversalvisualreward, ma2023livlanguageimagerepresentationsrewards, nair2022r3muniversalvisualrepresentation}
or via VQA-style binary success classifiers~\cite{du2023visionlanguagemodelssuccessdetectors}. 
More recently, the focus has shifted toward foundation models to build generalist progress estimators. Recent work has explored fine-tuning VLMs on large-scale datasets of successful and failed trajectories to predict discretized progress scores~\cite{lee2026roborewardgeneralpurposevisionlanguagereward}, as well as modeling distance-to-goal values for precise robotic manipulation~\cite{tan2025robodopaminegeneralprocessreward}. To improve generalization without relying heavily on human preference annotations, other approaches introduce auxiliary preference prediction objectives that compare heterogeneous trajectories alongside direct progress estimation~\cite{liang2026robometerscalinggeneralpurposerobotic}. Concurrently, a training-free line of research investigates zero-shot VLMs as temporal value estimators using in-context trajectory shuffling~\cite{budzianowski2026opengvlbenchmarkingvisual,ma2024visionlanguagemodelsincontext}, while alternative methods extract continuous progress signals directly from internal token probabilities to avoid the instability of numeric VLM outputs~\cite{chen2026toprewardtokenprobabilitieshidden}.

Inspired by these dense temporal formulations, our work adapts progress estimation to the domain of accident anticipation by inverting the concept: rather than tracking the closeness to task success, we track the temporal proximity to catastrophic failure. 
\section{Method}
\label{sec:method}

In this paper, we develop a video monitoring system to anticipate accidents before they happen, \ie, in an online manner. Given the driving situation observed from the perspective of the ego-vehicle, our goal is to continuously increase the warning signal if the vehicle is on a trajectory likely to result in an accident. We hypothesize that there are observable cues in driving videos that intensify as an accident approaches; for example, a vehicle appearing increasingly larger before impact. To capture such cues, we first divide videos into temporal zones based on their proximity to an accident (\cref{subsec:problem_formulation}).
Then, we approach this problem as a video processing task and process each video, relying on progress in video foundation models (\cref{subsec:architecture}).
Finally, we propose a novel way of estimating the continuously increasing risk of an accident (\cref{subsec:progress_estimation}).
See \cref{fig:model_overview} for an overview.

\subsection{Problem formulation}
\label{subsec:problem_formulation}
We process driving videos in temporal windows to anticipate accidents. We evaluate each window $\bx_t \in \mathbb{R}^{N \times h \times w \times 3}$, containing the $N$ most recent frames, in terms of its likelihood of leading to an accident $a_t \in [0,1]$, with 1 representing moments that lead to an accident.

Accident anticipation datasets provide the time of the accident $t_{\text{acc}}$, but only a subset of them includes an anomaly onset label $t_{ai}$, denoting the first time step at which accident-related cues become visible. While this label is commonly used for evaluation, recent methods~\cite{zhao2025accident} avoid using it during training to reduce supervision. Moreover, such annotations are often subjective, dataset-dependent, and not consistently available across benchmarks; \eg, they are not provided on Nexar~\cite{moura2025nexar}. We, therefore, use a fixed horizon frame $t_h$ to partition each sequence into two temporal zones:
\begin{itemize}
    \item \textbf{Safe-Driving Zone:} The period of safe, nominal driving. This zone spans from the beginning of the sequence to a critical horizon frame, denoted as $t \in [0, t_h)$.
    \item \textbf{Critical Zone:} The period immediately preceding the collision, during which the system is expected to anticipate the event. This zone is defined as $t \in [t_h, t_{\text{acc}})$.
\end{itemize}

The horizon frame is set using $t_h = t_{\text{acc}} - H$, where $H$ is the anticipation-horizon duration. For a safe video containing no accidents, the horizon and accident frames are equivalent to the total video length, $t_h = t_{\text{acc}} = T$, \ie, the critical zone is empty. 
Ideally, an accident anticipation system must trigger warnings within the critical zone ($t \ge t_h$) to enable timely reactions.
Equally, the system should strictly suppress warnings during the safe-driving zone ($t < t_h$) to prevent excessive false alarms. We propose a novel evaluation metric in \cref{sec:metric} that considers both anticipation capacity in the critical zone and a low false alarm rate in the safe-driving zone.


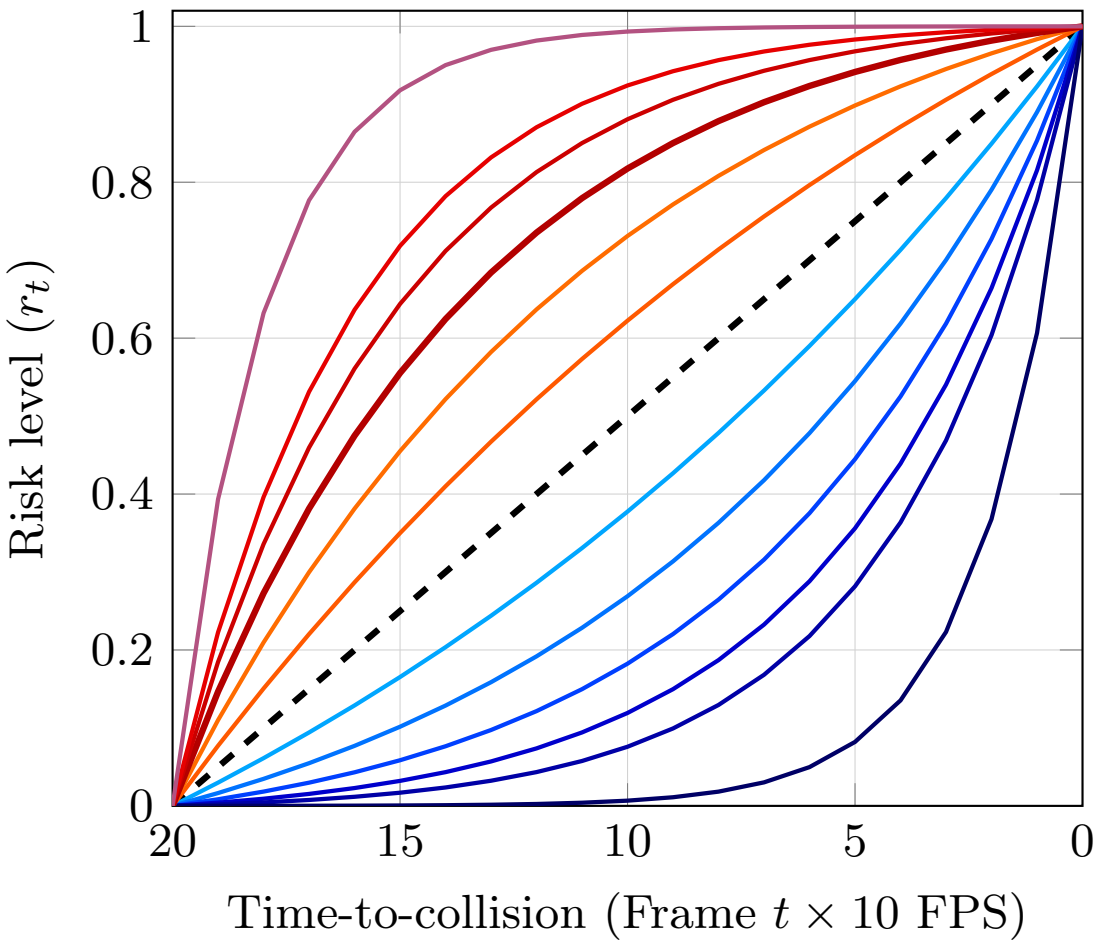
\begin{figure}
\centering
\begin{tikzpicture}
\begin{axis}[
    width=1\linewidth,
    height=0.9\linewidth,
    xlabel={Time-to-collision (Frame $t \times 10$ FPS)},
    ylabel={Risk level ($r_t$)},
    xmin=0, xmax=20,
    x dir=reverse,
    ymin=0, ymax=1.02,
    xtick={20,15,10,5,0},
    ytick={0,0.2,0.4,0.6,0.8,1.0},
    grid=both,
    grid style={line width=.1pt, draw=gray!20},
    major grid style={line width=.2pt, draw=gray!35},
    legend style={
        at={(0.5,-0.28)},
        anchor=north,
        legend columns=5,
        font=\scriptsize,
        draw=none,
        /tikz/every even column/.append style={column sep=0.25cm}
    },
    tick label style={font=\small},
    label style={font=\small},
]

\addplot[black, very thick, dashed, mark=none]
table[x=ttc, y=linear, col sep=comma]
{./figures/appendix/linear_exp_under_above_alphas.csv};

\addplot[blue!35!cyan, thick, mark=none]
table[x=ttc, y=exp_under_alpha_1, col sep=comma]
{./figures/appendix/linear_exp_under_above_alphas.csv};

\addplot[blue!55!cyan, thick, mark=none]
table[x=ttc, y=exp_under_alpha_2, col sep=comma]
{./figures/appendix/linear_exp_under_above_alphas.csv};

\addplot[blue!75!cyan, thick, mark=none]
table[x=ttc, y=exp_under_alpha_3, col sep=comma]
{./figures/appendix/linear_exp_under_above_alphas.csv};

\addplot[blue!80!black, thick, mark=none]
table[x=ttc, y=exp_under_alpha_4, col sep=comma]
{./figures/appendix/linear_exp_under_above_alphas.csv};

\addplot[blue!65!black, thick, mark=none]
table[x=ttc, y=exp_under_alpha_5, col sep=comma]
{./figures/appendix/linear_exp_under_above_alphas.csv};

\addplot[blue!40!black, thick, mark=none]
table[x=ttc, y=exp_under_alpha_10, col sep=comma]
{./figures/appendix/linear_exp_under_above_alphas.csv};

\addplot[orange!70!red, thick, mark=none]
table[x=ttc, y=exp_above_alpha_1, col sep=comma]
{./figures/appendix/linear_exp_under_above_alphas.csv};

\addplot[orange!85!red, thick, mark=none]
table[x=ttc, y=exp_above_alpha_2, col sep=comma]
{./figures/appendix/linear_exp_under_above_alphas.csv};

\addplot[red!70!black, very thick, mark=none]
table[x=ttc, y=exp_above_alpha_3, col sep=comma]
{./figures/appendix/linear_exp_under_above_alphas.csv};

\addplot[red!80!black, thick, mark=none]
table[x=ttc, y=exp_above_alpha_4, col sep=comma]
{./figures/appendix/linear_exp_under_above_alphas.csv};

\addplot[red!90!black, thick, mark=none]
table[x=ttc, y=exp_above_alpha_5, col sep=comma]
{./figures/appendix/linear_exp_under_above_alphas.csv};

\addplot[magenta!70!black, thick, mark=none]
table[x=ttc, y=exp_above_alpha_10, col sep=comma]
{./figures/appendix/linear_exp_under_above_alphas.csv};

\end{axis}
\end{tikzpicture}
\caption{\textbf{Varying $\alpha$.} Continuous risk curves with fast-increasing (red side) and slow-increasing (blue side) behavior obtained by varying $\alpha$. The linear case is shown with a dashed line.}
\label{fig:risk-targets-wrap}
\end{figure}

\subsection{Continuous risk estimation}
\label{subsec:progress_estimation}
Similar to prior work in accident anticipation~\cite{zhao2025accident, zou2026riskprop}, such models can be trained using a BCE loss. However, this formulation does not provide an explicit ordering between segments in terms of their proximity to an accident. To address this, we supervise the model using a monotonically increasing collision-proximity target.

We define the normalized temporal progress
$\tau = \dfrac{t-t_h}{H}$
and use it to formulate the temporal risk level $r_t$, which serves as our progress estimation target:
\begin{equation}
\label{eq:risk_target_exp}
r_t =
\begin{cases}
0, & t < t_h, \\[1mm]
\dfrac{1-\exp(-\alpha\tau)}
      {1-\exp(-\alpha)},
& t_h \leq t \leq t_{\text{acc}}.
\end{cases}
\end{equation}
The risk $r_t$ is strictly $0$ in the safe-driving zone. After the critical horizon $t_h$, it increases within the critical zone as a function of the normalized time $\tau$, approaching $1$ at $t_{\text{acc}}$. We explore both fast- and slow-increasing variants with different growth behavior by adjusting the non-zero curvature parameter, $\alpha$, as shown in \cref{fig:risk-targets-wrap}.

\subsection{Accident anticipation}
\label{subsec:architecture}
To capture the dynamics leading to an accident, we encode the window $\bx_t$ into a set of spatio-temporal tokens $\cZ_t$ using a video foundation model (FoMo):
\begin{equation}
    \cZ_t = \Phi_{\text{FoMo}}(\bx_t), \quad \cZ_t \in \mathbb{R}^{K \times D}.
\end{equation}
where $K$ denotes the number of tokens and $D$ is the hidden dimension. To leverage the pre-training of FoMo on large-scale datasets, we keep most layers frozen and fine-tune only the final few layers.

To obtain a global representation of the segment, we apply average pooling over the $K$ tokens, resulting in $\bz_t$. We then process $\bz_t$ with a lightweight MLP head to predict an accident score $\hat{r}_t$:
\begin{eqnarray}
    \bz_t &=& \Phi_{\text{pool}}(\cZ_t), \quad \bz_t \in \mathbb{R}^{D} \\
    \hat{r}_t &=& \Phi_{\text{MLP}} (\bz_t).
    \label{eq:mlp}
\end{eqnarray}
Segments in the critical zone receive continuous risk targets, while segments from the safe-driving zone are assigned zero risk.
See the model and the head architecture in \cref{fig:model_overview}.

Specificially, the MLP head is trained to approximate $r_t$ using a smooth $\mathcal{L}_{1}$ loss. \ours{} does not require a binary accident-classification objective; it directly optimizes and uses the continuous risk score during inference.

\section{New metrics for global risk evaluation}
\label{sec:metric}

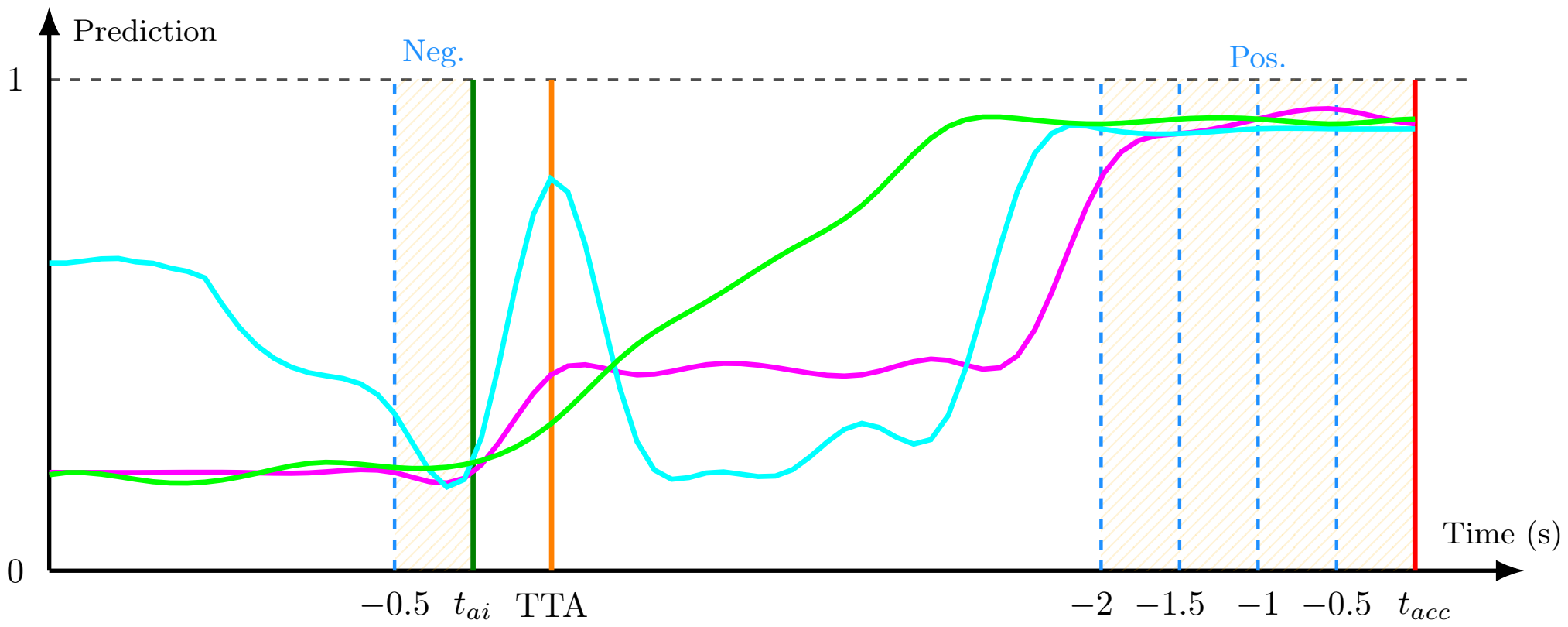
\begin{figure*}[t]
\centering

\resizebox{0.85\linewidth}{!}{
\begin{tikzpicture}

\draw[-{Latex},line width=1.2pt] (0.48,0) -- (15.52,0) node[above left,font=\small,align=left,yshift=-7pt,xshift=15pt] {Time (s)\\};
\draw[-{Latex},line width=1.2pt] (0.48,0) -- (0.48,5.75) node[below right,font=\small,xshift=3pt,yshift=-0.1pt] {Prediction};

\node[left,font=\normalsize] at (0.35,5.0) {1};
\node[left,font=\normalsize] at (0.35,0.0) {0};

\draw[black,dashed,line width=0.8pt,opacity=0.7] (0.48,5.0) -- (15.,5.0);

\draw[black,line width=1pt] (4.800,0) -- (4.800,0.35);
\draw[black,line width=1pt] (14.400,0) -- (14.400,0.35);

\fill[pattern=north east lines,pattern color=orange!60!yellow,opacity=0.4] (4.000,0) rectangle (4.800,5.0);
\fill[pattern=north east lines,pattern color=orange!60!yellow,opacity=0.4] (11.200,0) rectangle (14.400,5.0);

\draw[dodgerblue,dashed,line width=1pt] (13.600,0) -- (13.600,5.0);
\node[below,font=\normalsize] at (13.600,-0.10) {$-0.5$};
\draw[dodgerblue,dashed,line width=1pt] (12.800,0) -- (12.800,5.0);
\node[below,font=\normalsize] at (12.800,-0.10) {$-1$};
\draw[dodgerblue,dashed,line width=1pt] (12.000,0) -- (12.000,5.0);
\node[below,font=\normalsize] at (11.900,-0.10) {$-1.5$};
\draw[dodgerblue,dashed,line width=1pt] (11.200,0) -- (11.200,5.0);
\node[below,font=\normalsize] at (11.100,-0.10) {$-2$};

\draw[dodgerblue,dashed,line width=1pt] (4.000,0) -- (4.000,5.0);
\node[dodgerblue,above,font=\small] at (4.4,5.0) {Neg.};
\node[dodgerblue,above,font=\small] at (12.8,5.0) {Pos.};
\node[below,font=\normalsize] at (4.000,-0.10) {$-0.5$}; 

\draw[green!50!black,line width=1.5pt] (4.800,0) -- (4.800,5.0);
\draw[red,line width=1.5pt] (14.400,0) -- (14.400,5.0);

\draw[orange,line width=1.5pt] (5.600,0) -- (5.600,5.0);

\node[below,font=\normalsize] at (4.800,-0.10) {$t_{ai}$};
\node[below,font=\normalsize] at (14.500,-0.10) {$t_{acc}$};

\node[below,font=\normalsize] at (5.600,-0.10) {TTA};

\draw[mplmagenta,line width=1.5pt,line cap=butt] plot coordinates {(0.480,1.001) (0.656,1.000) (0.832,1.000) (1.009,1.000) (1.185,0.999) (1.361,0.999) (1.537,1.000) (1.713,1.001) (1.890,1.002) (2.066,1.002) (2.242,1.002) (2.418,1.000) (2.594,0.996) (2.771,0.993) (2.947,0.992) (3.123,0.996) (3.299,1.007) (3.475,1.020) (3.652,1.029) (3.828,1.024) (4.004,0.999) (4.180,0.952) (4.356,0.906) (4.533,0.893) (4.709,0.941) (4.885,1.080) (5.061,1.301) (5.237,1.558) (5.414,1.805) (5.590,1.992) (5.766,2.084) (5.942,2.097) (6.118,2.065) (6.295,2.020) (6.471,1.994) (6.647,2.001) (6.823,2.030) (6.999,2.066) (7.176,2.097) (7.352,2.111) (7.528,2.109) (7.704,2.093) (7.881,2.069) (8.057,2.040) (8.233,2.012) (8.409,1.990) (8.585,1.982) (8.762,1.994) (8.938,2.031) (9.114,2.082) (9.290,2.129) (9.466,2.155) (9.643,2.142) (9.819,2.093) (9.995,2.052) (10.171,2.067) (10.347,2.187) (10.524,2.453) (10.700,2.840) (10.876,3.280) (11.052,3.705) (11.228,4.047) (11.405,4.264) (11.581,4.380) (11.757,4.429) (11.933,4.446) (12.109,4.461) (12.286,4.487) (12.462,4.522) (12.638,4.562) (12.814,4.603) (12.990,4.644) (13.167,4.678) (13.343,4.700) (13.519,4.705) (13.695,4.688) (13.871,4.653) (14.048,4.611) (14.224,4.573) (14.400,4.550)};
\draw[mplcyan,line width=1.5pt,line cap=butt] plot coordinates {(0.480,3.134) (0.656,3.134) (0.832,3.154) (1.009,3.176) (1.185,3.180) (1.361,3.145) (1.537,3.131) (1.713,3.082) (1.890,3.048) (2.066,2.982) (2.242,2.714) (2.418,2.478) (2.594,2.295) (2.771,2.163) (2.947,2.073) (3.123,2.016) (3.299,1.985) (3.475,1.957) (3.652,1.903) (3.828,1.793) (4.004,1.594) (4.180,1.304) (4.356,1.017) (4.533,0.852) (4.709,0.928) (4.885,1.356) (5.061,2.091) (5.237,2.922) (5.414,3.629) (5.590,3.994) (5.766,3.855) (5.942,3.324) (6.118,2.595) (6.295,1.861) (6.471,1.313) (6.647,1.026) (6.823,0.931) (6.999,0.948) (7.176,0.995) (7.352,1.006) (7.528,0.983) (7.704,0.959) (7.881,0.964) (8.057,1.029) (8.233,1.159) (8.409,1.311) (8.585,1.440) (8.762,1.500) (8.938,1.458) (9.114,1.359) (9.290,1.289) (9.466,1.335) (9.643,1.582) (9.819,2.056) (9.995,2.665) (10.171,3.303) (10.347,3.863) (10.524,4.249) (10.700,4.455) (10.876,4.532) (11.052,4.528) (11.228,4.495) (11.405,4.469) (11.581,4.453) (11.757,4.447) (11.933,4.448) (12.109,4.455) (12.286,4.466) (12.462,4.479) (12.638,4.492) (12.814,4.501) (12.990,4.505) (13.167,4.505) (13.343,4.504) (13.519,4.501) (13.695,4.499) (13.871,4.499) (14.048,4.499) (14.224,4.499) (14.400,4.500)};
\draw[mpllime,line width=1.5pt,line cap=butt] plot coordinates {(0.480,0.977) (0.656,0.999) (0.832,0.999) (1.009,0.983) (1.185,0.958) (1.361,0.930) (1.537,0.906) (1.713,0.893) (1.890,0.892) (2.066,0.902) (2.242,0.923) (2.418,0.954) (2.594,0.991) (2.771,1.031) (2.947,1.067) (3.123,1.093) (3.299,1.104) (3.475,1.099) (3.652,1.084) (3.828,1.066) (4.004,1.050) (4.180,1.041) (4.356,1.042) (4.533,1.054) (4.709,1.081) (4.885,1.122) (5.061,1.181) (5.237,1.261) (5.414,1.364) (5.590,1.492) (5.766,1.646) (5.942,1.817) (6.118,1.992) (6.295,2.159) (6.471,2.306) (6.647,2.429) (6.823,2.537) (6.999,2.636) (7.176,2.736) (7.352,2.843) (7.528,2.955) (7.704,3.069) (7.881,3.179) (8.057,3.282) (8.233,3.377) (8.409,3.474) (8.585,3.584) (8.762,3.717) (8.938,3.880) (9.114,4.062) (9.290,4.244) (9.466,4.404) (9.643,4.524) (9.819,4.593) (9.995,4.621) (10.171,4.621) (10.347,4.606) (10.524,4.587) (10.700,4.571) (10.876,4.558) (11.052,4.551) (11.228,4.550) (11.405,4.557) (11.581,4.569) (11.757,4.582) (11.933,4.596) (12.109,4.606) (12.286,4.611) (12.462,4.612) (12.638,4.608) (12.814,4.599) (12.990,4.585) (13.167,4.570) (13.343,4.557) (13.519,4.550) (13.695,4.552) (13.871,4.563) (14.048,4.578) (14.224,4.592) (14.400,4.600)};

\end{tikzpicture}}


\caption{\textbf{Problem with current evaluation metrics.}
Standard AUC evaluates predictions only within local temporal windows: negatives are sampled around anomaly onset ($t_{ai}-0.5$) and positives close to the accident ($t_{acc}-2$), illustrated by the yellow hatched regions. As a result, the {\textcolor{mplcyan}{cyan}}, {\textcolor{mplmagenta}{magenta}}, and {\textcolor{mpllime}{green}} curves achieve similarly high AUC (near 1) and identical TTA, since they rise relative to the pre-anomaly region at comparable times ({\textcolor{orange}{orange}} line). However, their global behavior differs significantly. The {\textcolor{mplcyan}{cyan}} curve produces early false alarms before $t_{ai}$, while the {\textcolor{mplmagenta}{magenta}} curve shows weak progression toward the accident. The {\textcolor{mpllime}{green}} curve exhibits the desired behavior: low risk before $t_{ai}$, a clear increase after anomaly onset, and steadily rising risk as $t_{acc}$ ({\textcolor{red}{red}} line) approaches.}
\label{fig:metrics}
\end{figure*}

\subsection{Current state of evaluation}
\label{sec:current_metrics} 

\textbf{AUC} is a standard metric for accident anticipation; however, it requires defining positive and negative samples. Positives are defined at 1.5, 1.0, 0.5, and 0.0 seconds before the accident, with the last corresponding to the moment of impact. Negatives are sampled at a certain temporal distance from the accident, but not too far, \ie, from frames up to 0.5~s before the anomaly onset.

\textbf{(mean) Time-To-Accident (mTTA)} evaluates how early a model can anticipate an accident. It is computed based on the first significant prediction peak after the ground-truth anomaly onset ($t_{ai}$), indicating the earliest time at which the model detects the impending crash.

\boldquestion{What is missing in current metrics?}
Although these metrics provide useful measures of anticipation performance, they evaluate predictions only at selected temporal intervals. As shown in \cref{fig:metrics}, this fixed-interval evaluation focuses on a narrow temporal window when comparing different methods. Moreover, these metrics often rely on dataset-specific thresholds that must be tuned for each dataset.
 
This local nature of evaluation can obscure important differences in model behavior over time. In particular, these metrics do not capture the overall shape of the predicted risk curve. As illustrated in \cref{fig:metrics}, three different prediction curves can yield very similar AUC and TTA values because evaluation is restricted to local temporal windows. However, in accident anticipation, evaluating only a few isolated time snippets is insufficient. From a safety perspective, a reliable model should avoid producing high-risk predictions before the anomaly occurs, thereby minimizing false alarms, while increasing its predictions only after visual cues of an upcoming accident become observable.

\subsection{Sequence-level risk measures}

We build on the Separation Score introduced in PRE-ACT~\cite{preact2026hicsonmez} and complement it with pre-anomaly score variability and Temporal Ordering Accuracy (TOA). Together, these measures assess the level, variability, and temporal ordering of predictions throughout the available sequence.

For each video, let $\hat{r}_i \in [0,1]$ denote the evaluated risk score at timestamp $t_i$, measured in seconds. For sliding-window predictions, $t_i$ corresponds to the final frame of the input window. We define the pre-anomaly and post-anomaly index sets as
\begin{equation}
\begin{aligned}
\mathcal{I}_{\mathrm{pre}}
&= \{i \mid t_i < t_{\mathrm{ai}}\}, \\
\mathcal{I}_{\mathrm{post}}
&= \{i \mid t_{\mathrm{ai}} \leq t_i \leq t_{\mathrm{acc}}\},
\end{aligned}
\end{equation}
where $N_{\mathrm{pre}} = |\mathcal{I}_{\mathrm{pre}}|$ and $N_{\mathrm{post}} = |\mathcal{I}_{\mathrm{post}}|$ are the total number of items in each set.

\boldparagraph{Risk separation}
Following PRE-ACT, we compute the mean predicted risk before anomaly onset and between onset and the accident,
\begin{equation}
\begin{aligned}
s_{\mathrm{pre}}
&= \frac{1}{N_{\mathrm{pre}}}
   \sum_{i \in \mathcal{I}_{\mathrm{pre}}} \hat{r}_i, \\
s_{\mathrm{post}}
&= \frac{1}{N_{\mathrm{post}}}
   \sum_{i \in \mathcal{I}_{\mathrm{post}}} \hat{r}_i.
\end{aligned}
\end{equation}
Lower $s_{\mathrm{pre}}$ indicates less premature risk activation, while higher $s_{\mathrm{post}}$ indicates stronger predictions after onset. The Separation Score combines these quantities as
\begin{equation}
s = \frac{(1-s_{\mathrm{pre}})+s_{\mathrm{post}}}{2}.
\end{equation}
A higher score indicates a clearer separation between the two intervals. However, these averages do not describe how predictions vary within either interval.

\boldparagraph{Pre-anomaly score variability}
To complement $s_{\mathrm{pre}}$, we measure the standard deviation over all available pre-anomaly predictions,
\begin{equation}
\sigma_{\mathrm{pre}}
=
\sqrt{
\frac{1}{N_{\mathrm{pre}}}
\sum_{i \in \mathcal{I}_{\mathrm{pre}}}
\left(\hat{r}_i-s_{\mathrm{pre}}\right)^2
}.
\end{equation}
This measure captures variation in predicted risk that the mean alone may conceal. It must be interpreted alongside $s_{\mathrm{pre}}$, since consistently high predictions could also have low variability. Moreover, $\sigma_{\mathrm{pre}}$ does not account for the temporal ordering of the scores and should not be interpreted as a complete measure of temporal stability.

\boldparagraph{Temporal ordering}
We introduce TOA to assess whether later observations receive scores at least as high as earlier observations between anomaly onset and the accident. For a minimum temporal separation $\delta > 0$, we define
\begin{equation}
\mathcal{P}_{\delta}
=
\left\{
(i,j) \in \mathcal{I}_{\mathrm{post}}^2
\mid t_j-t_i \geq \delta
\right\}.
\end{equation}
TOA is the fraction of these pairs with non-decreasing predictions,
\begin{equation}
\mathrm{TOA}_{\delta}
=
\frac{1}{|\mathcal{P}_{\delta}|}
\sum_{(i,j)\in\mathcal{P}_{\delta}}
\mathbf{1}\!\left(\hat{r}_j \geq \hat{r}_i\right).
\end{equation}
We use $\delta = 0.5\,\mathrm{s}$ to evaluate ordering across temporally separated observations.

Tied predictions receive full credit. Consequently, a constant prediction achieves $\mathrm{TOA}_{\delta}=1$, regardless of its magnitude. TOA measures agreement with non-decreasing ordering and does not, by itself, establish that risk increases toward the accident or that warnings are timely. We interpret it jointly with the Separation Score and conventional anticipation metrics. To make the contribution of ties explicit, we also report the fraction of evaluated pairs with equal scores,
\begin{equation}
q_{\delta}
=
\frac{1}{|\mathcal{P}_{\delta}|}
\sum_{(i,j)\in\mathcal{P}_{\delta}}
\mathbf{1}\!\left(\hat{r}_j = \hat{r}_i\right).
\end{equation}

\begin{table*}[h]
    \centering
    \caption{\textbf{Detailed statistics of the datasets used in our experiments.} ``Acc.'' and ``Norm.'' denote accident and normal videos, respectively.}
    \label{tab:dataset_statistics}
    \begin{tabular}{llrrrrcc}
        \toprule
        \textbf{Dataset} &
        \textbf{Split} &
        \textbf{Total} &
        \textbf{Acc.} &
        \textbf{Norm.} &
        \textbf{Video length} &
        \textbf{FPS} \\
        \midrule

        \multirow{2}{*}{MM-AU (CAP)}
        & Train & 8,959 & 8,959 & 0 & Variable & 10/20/30 \\
        & Test  &   800 &   800 & 0 & Variable & 10/20/30 \\
        \midrule
        
        \multirow{2}{*}{MM-AU (DADA)}
        & Train & 1,771 & 1,771 & 0 & $\sim$11 s (avg.) & 30 \\
        & Test  &   198 &   198 & 0 & $\sim$11 s (avg.) & 30 \\
        \midrule

        \multirow{2}{*}{Nexar}
        & Train & 1,500 & 750 & 750 & $\sim$40 s & 30 \\
        & Test  & 1,344 & 672 & 672 & $\sim$10 s & 30 \\
        \midrule

        \multirow{2}{*}{DAD}
        & Train & 1,284 & 455 & 829 & 5 s & 20 \\
        & Test  &   466 & 165 & 301 & 5 s & 20 \\

        \bottomrule
    \end{tabular}
\end{table*}

\boldparagraph{Aggregation and eligibility}
We compute each measure independently for each video and report its arithmetic mean over eligible videos, giving every video equal weight. In particular, the reported $\sigma_{\mathrm{pre}}$ is the mean of the per-video standard deviations.

Videos without predictions in a required interval are excluded from the corresponding measure. The Separation Score requires both intervals to be nonempty, while TOA and the tied-pair fraction require at least one eligible pair. A single pre-anomaly prediction yields $\sigma_{\mathrm{pre}}=0$. For each measure, comparisons use the same eligible videos across methods, and we report the number of contributing videos.

\section{Experiments}
\label{sec:exp}

\subsection{Experimental setup}
\label{sec:setup}

\boldparagraph{Datasets} We conduct experiments on three established crash anticipation benchmarks: MM-AU~\cite{fang2024abductive}, DAD~\cite{chan2016anticipating}, and Nexar~\cite{moura2025nexar}. 
MM-AU contains two splits: DADA~\cite{fang2021dada}, a driver-attention-oriented dashcam accident dataset with 1,771 training and 198 test videos recorded at 30 FPS, and CAP~\cite{fang2022cognitive}, a larger-scale accident understanding dataset with richer scenario diversity, containing 8,959 training and 800 test videos with varying FPS values. 
We train and evaluate our models separately on the DADA and CAP splits. 
The DAD dataset consists of 1,284 training and 466 test videos with fixed five-second clips at 20 FPS. Although it does not provide exact accident-time annotations and only contains accidents between non-ego vehicles, it remains challenging.
The Nexar Dashcam Collision Prediction Dataset contains 1,500 training videos and 1,344 test videos, with balanced accident and non-accident samples. 
Since the challenge permits the use of public datasets, we first train on CAP and then fine-tune it on Nexar.

In \cref{tab:dataset_statistics}, we present detailed statistics of the accident anticipation datasets. 
For CAP and DADA, we use clips preceding the horizon boundary $t_h$ as zero-risk training segments; no anomaly-onset annotations $t_{ai}$ are used during training. For Nexar and DAD, accident-free videos provide additional zero-risk segments.

\begin{table*}
\caption{\textbf{Results on MM-AU.} We report results on the CAP~\cite{fang2022cognitive} (top) and DADA~\cite{fang2021dada} (bottom) splits of MM-AU~\cite{fang2024abductive}. Our method consistently outperforms prior work across almost all metrics by substantial margins, with improvements becoming more pronounced closer to the accident. We present separate results using TOP (above) and RiskProp (below) evaluation strategies. $\dagger$ computed by us using official code.}
\label{tab:cap_dada_sota}

\centering
\begin{tabular}{llcccccc}
\toprule 
& {Method} & AUC$_{0.0s}^{0.1}$ & AUC$_{0.5s}^{0.1}$ & AUC$_{1.0s}^{0.1}$ &  AUC$_{1.5s}^{0.1}$ & mAUC$^{0.1}$ & mTTA$^{0.1}$ \\
\midrule 
    
\multirow{9}{*}{\rotatebox{90}{CAP}} & 
CAP~\cite{fang2022cognitive}   & 0.042 &  0.040 & 0.030 & 0.037 & 0.036 & 0.637 \\
& DRIVE~\cite{bao2021drive}       &  0.129 & 0.117 & 0.108 & 0.123 & 0.116 & 0.395 \\
& DSTA~\cite{karim2022dynamic}    & 0.559 &  0.386 & 0.282 & 0.191 & 0.286 & 0.804 \\
& GSC~\cite{wang2023gsc}         &   0.609 & 0.418 & 0.297 & 0.199 & 0.305 & 0.817 \\
& TOP~\cite{zhao2025accident}    &  0.838 & 0.675 & 0.398 & \textbf{0.214}& 0.429 & 0.864 \\
& PRE-ACT~\cite{preact2026hicsonmez}    &  {0.887}&{0.775} & {0.465} & 0.202 & {0.481}& {1.125}\\

& {\ours} & \textbf{0.899}&\textbf{0.803} & \textbf{0.500} & 0.198 & \textbf{0.501} & \textbf{1.164}\\

\cmidrule(lr){2-8} 
& RiskProp~\cite{zou2026riskprop}      &   - & - & - & - & 0.483 & {1.207} \\
& {\ours} & {0.912}&{0.842} & {0.613} & 0.295 & {0.584} & {1.254}\\

\midrule 
\midrule 

\multirow{9}{*}{\rotatebox{90}{DADA}} & 
CAP~\cite{fang2022cognitive}    & 0.032 &   0.037 & 0.067 & 0.064 & 0.056 & 0.496 \\
& DRIVE~\cite{bao2021drive}       & 0.101 &  0.063 & 0.077 & 0.088 & 0.076 & 0.226 \\
& DSTA~\cite{karim2022dynamic}     &   0.473 & 0.328 & 0.221 & 0.135 & 0.228 & 0.695 \\
& GSC~\cite{wang2023gsc}          &  0.514 & 0.350 & 0.238 & 0.139 & 0.242 & 0.703 \\
& TOP~\cite{zhao2025accident}    & 0.790 &  0.567 & 0.288 & {0.140} & 0.332 & 0.885 \\
& PRE-ACT~\cite{preact2026hicsonmez} & {0.861} & {0.751} & {0.398} & {0.170}&{0.440}& {1.069} \\

& {\ours} & \textbf{0.902} & \textbf{0.786} & \textbf{0.444} & \textbf{0.224}&\textbf{0.485}& \textbf{1.125} \\

\cmidrule(lr){2-8} 

& RiskProp~\cite{zou2026riskprop} $\dagger$   &   0.671 & 0.436 & 0.257 & {0.145} & 0.279 & {0.712} \\

& {\ours} & {0.921} & {0.827} & {0.506} & {0.260} & {0.531}& {1.152} \\
\bottomrule 
\end{tabular}
\end{table*}

\boldparagraph{Implementation details}
We preprocess input videos by resizing frames to $224 \times 224$ and subsampling them at 10~FPS. Based on training data statistics, we set the anticipation-horizon duration $H$ to 2 seconds. During training, we sample 5-frame clips from segments preceding the accident frame $t_{\text{acc}}$. 
To reduce redundancy between highly similar clips, we use a training stride of 0.5 seconds.
We set $\alpha = 5$ in the risk level function in \cref{eq:risk_target_exp}.

Our default video encoder is the large version of VideoMAE~\cite{tong2022videomae}, pre-trained in a self-supervised manner on Kinetics-400~\cite{kay2017kinetics}. The progress head consists of two linear layers with GELU activations~\cite{hendrycks2016gelu}. Our model, \ours, has 306M total parameters, of which 54M are trainable. We train the task head together with the last four layers of the video encoder for 10 epochs using a batch size of 128 on 4 NVIDIA A100 GPUs. The learning rates are set to $2\mathrm{e}{-5}$ for the video encoder and $2\mathrm{e}{-4}$ for the progress head. 
VideoMAE~\cite{tong2022videomae} takes, by default, $16$ frames as input. In order to feed $5$ frames (\ie 0.5 second clips), we devised a padding scheme. We repeat each frame 3 times, except for the last one, which we repeat 4 times. 

During inference, we apply the model in a sliding-window fashion over the video. Since the progress head has an unconstrained linear output, during evaluation, we clip predictions to \([0,1]\).

\boldparagraph{Baselines}
We compare our method with recent works, specifically 
AdaLEA~\cite{Suzuki_2018_CVPR},
CAP~\cite{fang2022cognitive}, 
DRIVE~\cite{bao2021drive}, 
DSTA~\cite{karim2022dynamic}, 
GSC~\cite{wang2023gsc}, 
CRASH~\cite{liao2024crash},
MASTTA~\cite{patera2025multi},
CCAF-Net~\cite{liu2025ccaf},
TAP~\cite{zhong2025early},
TOP~\cite{zhao2025accident}, 
RiskProp~\cite{zou2026riskprop}, and
PRE-ACT~\cite{preact2026hicsonmez}.

\subsection{Evaluation Methodology}
\label{sec:eval_methodology}

The commonly used metrics for accident anticipation are sensitive to how positive and negative evaluation regions are defined. As illustrated in \cref{fig:metrics}, there is relatively broad agreement on the positive regions, since horizon-based mAUC evaluation naturally defines them with respect to the time remaining until the accident. In contrast, there is no standardized protocol for selecting negative regions.

In this work, we define the positive region as the final $2.0$ seconds preceding the accident. For datasets that provide anomaly-onset annotations, $t_{ai}$, we define the negative region as the $0.5$-second interval immediately preceding the anomaly onset and use the maximum prediction within this interval. This region is intended to capture challenging safe-driving examples, as it corresponds to the portion of normal driving closest to the onset of anomalous behavior. However, when the interval between $t_{ai}$ and the accident time $t_{acc}$ is shorter than $2.0$ seconds, this negative region overlaps with the positive anticipation horizon. In such cases, we discard the corresponding negative region to avoid ambiguity between positive and negative samples.

Nexar and DAD do not provide anomaly-onset annotations; instead, they include dedicated negative videos containing no accidents. For these datasets, we use the maximum prediction over each negative video as the negative score. The positive-region definition remains unchanged, using the final $2.0$ seconds before the accident.

\subsubsection{How RiskProp Evaluates}
\label{app:eval_riskprop}

We inspect the evaluation strategy of RiskProp~\cite{zou2026riskprop} and see some discrepancies with respect to ours. 

\textbf{RiskProp adopts a collision-anchored strategy for selecting negative regions.} A negative sample is constructed only when at least \(3.5\,\mathrm{s}\) of video is available before the accident. At test time, RiskProp samples a sequence of $3.0$ seconds snippets. For sufficiently long videos, the negative sequence is taken from the beginning of the video; otherwise, the sequence is shifted such that its final frame lies exactly \(3.0\,\mathrm{s}\) before the accident. Importantly, this selection is defined solely with respect to the accident time \(t_{\mathrm{acc}}\) and does not use the anomaly-onset annotation \(t_{ai}\). For horizon-based AUC evaluation, the negative score is then obtained from the maximum prediction over the final five predictions of this negative sequence, corresponding to a \(0.5\,\mathrm{s}\) interval. 

In contrast to anomaly-onset-based strategies, RiskProp, therefore, defines the negative evaluation region relative to a fixed temporal margin from the collision rather than the beginning of anomalous behavior.

To ensure a fair comparison, we additionally evaluate \ours using the same positive and negative regions adopted by RiskProp on MM-AU subsets. Since RiskProp uses a different anticipation-horizon duration $H$, it is non-trivial to directly apply our default evaluation protocol to its predictions.

\subsection{Quantitative results}

\boldparagraph{MM-AU \cite{fang2024abductive}}
We compare our method with prior work in \tabref{tab:cap_dada_sota} on the CAP~\cite{fang2022cognitive} and DADA~\cite{fang2021dada} splits of MM-AU, using the baseline results reported in \cite{zhao2025accident}. Our method surpasses the current state-of-the-art by $2$ points on CAP and over $4.5$ points on DADA in terms of mAUC$^{0.1}$. 
The improvement on CAP further increases to almost $3$ points at shorter horizons (AUC$_{0.5s}$), where positive frames are closer to the collision, highlighting the effectiveness of our risk formulation in emphasizing near-accident scenarios. 
Our method also anticipates accidents earlier than prior approaches on DADA, improving mTTA by \textbf{56~ms}.

We further compare \ours and RiskProp using the RiskProp evaluation strategy. Under these matched settings, \ours substantially outperforms the officially reported RiskProp result. \textbf{This comparison highlights the importance of aligning the evaluation protocol, particularly the definition of positive and negative regions, when comparing accident anticipation methods.}

\begin{table}
\caption{\textbf{Results on Nexar dataset.}
Baseline numbers are directly taken from RiskProp.}
\label{tab:nexar_map}

\setlength{\tabcolsep}{3pt}

\begin{tabular*}{\columnwidth}{@{\extracolsep{\fill}}lcccc@{}}
\toprule
Method & mAP & mAUC & mAUC\textsuperscript{0.1} & mTTA\textsuperscript{0.1} \\
\midrule

AdaLEA~\cite{Suzuki_2018_CVPR}   & 0.832 & 0.828 & 0.378 & 0.858 \\
GSC~\cite{wang2023gsc}      & 0.811 & 0.802 & 0.322 & 0.839 \\
CAP~\cite{fang2022cognitive}      & 0.793 & 0.817 & 0.315 & 0.801 \\
CRASH~\cite{liao2024crash}    & 0.846 & 0.832 & 0.393 & 0.857 \\
RiskProp~\cite{zou2026riskprop} & 0.870 & 0.869 & 0.472 & 0.958 \\
PRE-ACT~\cite{preact2026hicsonmez}
         & 0.895 & 0.895 & 0.510 & 1.285 \\
\midrule
{\ours}  & \textbf{0.918}
         & \textbf{0.908}
         & \textbf{0.620}
         & \textbf{1.325} \\
\bottomrule
\end{tabular*}

\end{table}

\boldparagraph{Nexar \cite{moura2025nexar}}
Nexar~\cite{moura2025nexar} differs from MM-AU~\cite{fang2024abductive} in two main ways. First, the positive videos (\ie, videos containing an accident) in the test set are trimmed either 0.5, 1.0, or 1.5 seconds before the accident occurs. Hence, they do not include the accident frames. Second, the dataset does not provide ``anomaly onset'' labels for the positive videos in the test set.

To calculate mTTA and Separation Score (recall that both require a \(t_{ai}\) annotation), we artificially set the ``anomaly onset'' label to the same point as \(t_h\). Specifically, we set \(t_{ai}\) exactly 2.0 seconds before the accident occurs.

In \cref{tab:nexar_map}, we compare \ours against recent methods and report results using standard metrics, including mAP, mAUC, mTTA, and Separation Score. We take the baseline results directly from RiskProp~\cite{zou2026riskprop}. Our method demonstrates strong performance on Nexar, outperforming the previous state-of-the-art method PRE-ACT~\cite{preact2026hicsonmez} by $\mathbf{2.3}$ and $\mathbf{11.0}$ points on mAP and mAUC$^{0.1}$, respectively.

\begin{table}
\caption{\textbf{Results on DAD.}}
\centering
\setlength{\tabcolsep}{3pt}

\begin{tabular*}{\columnwidth}{@{\extracolsep{\fill}}lcccc@{}}
\toprule
Method & mAP & mTTA & mAUC & mAUC$^{0.1}$  \\
\midrule 

AdaLEA~\cite{Suzuki_2018_CVPR}      & 0.532 &  3.43 & - & - \\
CCAF-Net~\cite{liu2025ccaf}    & 0.718 &  \textbf{4.15} & - & -\\
MASTTA~\cite{patera2025multi}      & 0.702 &  3.96 & - & -\\
TAP~\cite{zhong2025early}         & 0.727 &  3.98 & - & -\\
PRE-ACT~\cite{preact2026hicsonmez}         & 0.741 &  4.12 & 0.812 & 0.423 \\
\midrule
\ours       & \textbf{0.773} & 4.10 & \textbf{0.819} & \textbf{0.481} \\

\bottomrule 
\end{tabular*}
\label{tab:dad_results}
\end{table}

\begin{table*}
\caption{\textbf{Zero-shot evaluation.} We train our model on the largest subset, CAP, and evaluate it on DADA and Nexar. As indicated by the performance differences (diff.; {\textcolor{green!30!black}{increase}} and {\textcolor{MyRed}{decrease}}) relative to models trained on each dataset’s own training set; our model generalizes well to DADA, and a performance drop on Nexar showing a larger domain gap.}
\label{tab:zero_shot_eval}

\centering
\begin{tabular}{llrrrrrrr}
\toprule 
{Train} & Test & AUC$_{0.0s}^{0.1}$ & AUC$_{0.5s}^{0.1}$ & AUC$_{1.0s}^{0.1}$ &  AUC$_{1.5s}^{0.1}$ & mAUC$^{0.1}$ & mTTA$^{0.1}$  & $s$\\
\midrule 

\multirow{4}{*}{CAP} & DADA & 0.908 & 0.830 & 0.498 & 0.172 & 0.500 &  1.140 & 0.770 \\

\multicolumn{2}{r}{\scriptsize diff. }
& {\scriptsize\textcolor{green!30!black}{0.006}}
& {\scriptsize\textcolor{green!30!black}{0.044}}
& {\scriptsize\textcolor{green!30!black}{0.054}}
& {\scriptsize\textcolor{MyRed}{0.052}}
& {\scriptsize\textcolor{green!30!black}{0.015}}
& {\scriptsize\textcolor{green!30!black}{0.015}} 
& {\scriptsize\textcolor{green!30!black}{0.007}}\\

 & Nexar & N/A & 0.604 & 0.449 & 0.305 & 0.453 & 1.156 & 0.647 \\
 \multicolumn{2}{r}{\scriptsize diff. }
& {\scriptsize\textcolor{black}{N/A}}
& {\scriptsize\textcolor{MyRed}{0.107}}
& {\scriptsize\textcolor{MyRed}{0.102}}
& {\scriptsize\textcolor{MyRed}{0.133}}
& {\scriptsize\textcolor{MyRed}{0.114}}
& {\scriptsize\textcolor{MyRed}{0.091}}
& {\scriptsize\textcolor{green!30!black}{0.016}} \\

\bottomrule 
\end{tabular}
\end{table*}

\begin{table*}
\caption{\textbf{Effect of CAP pretraining.} We compare initialization of the model weights using VideoMAE (\xmark) and CAP pretrained (\cmark) before training the model on each target dataset. CAP pretraining significantly boosts the performance on every dataset.}
\label{tab:app_pretrain}

\renewcommand{\arraystretch}{1.2}

\centering
\begin{tabular}{cc|ccccccc}
\toprule 
 & Pre. & AUC$_{0.0s}^{0.1}$ & AUC$_{0.5s}^{0.1}$ & AUC$_{1.0s}^{0.1}$ &  AUC$_{1.5s}^{0.1}$ & mAUC$^{0.1}$ & mTTA$^{0.1}$  & $s$ \\
\midrule 

\multirow{2}{*}{\rotatebox{90}{\scriptsize DADA}} &  \xmark & {0.902} & {0.786} & {0.444} & \textbf{0.224}& {0.485}& {1.125} & 0.763 \\

& \cmark & \textbf{0.912} 	& \textbf{0.819} & \textbf{0.505}	& 	{0.206} & \textbf{0.510} & \textbf{1.162} & \textbf{0.823} \\
\midrule

\multirow{2}{*}{\rotatebox{90}{\scriptsize Nexar}} & \xmark & N/A & {0.711} & {0.551} & {0.438} & {0.567}& {1.247} & {0.631}  \\

& \cmark & N/A &\textbf{0.727} & \textbf{0.650} & \textbf{0.484} & \textbf{0.620}& \textbf{1.325} & \textbf{0.656}  \\

\midrule

\multirow{2}{*}{\rotatebox{90}{\scriptsize DAD}} &  \xmark &{0.705}&{0.697} & {0.444} & \textbf{0.302} & {0.481} & {1.809} & N/A  \\

& \cmark & \textbf{0.740} 	& \textbf{0.724} & \textbf{0.522}	& 	{0.301} & \textbf{0.516} & \textbf{1.818} & N/A \\

\bottomrule 
\end{tabular}
\end{table*}

\boldparagraph{DAD \cite{chan2016anticipating}}
As mentioned before, DAD does not provide exact accident-time annotations but guaranties that the accident happens in the last 10 frames of each 100 frame (20 FPS) video. Hence, the common practice assumes that the anomaly starts at the first frame and the accident occurs at frame 90, yielding a maximum possible mTTA of 4.5 seconds.

We present the results of \ours on the DAD dataset using standard metrics in \cref{tab:dad_results}. \ours achieves the best mAP among the compared methods, reaching 0.773 compared to 0.741 for PRE-ACT and 0.727 for TAP. Its mTTA of 4.10 seconds is also competitive with prior work, further demonstrating that the proposed continuous risk formulation generalizes beyond the MM-AU and Nexar benchmarks.

\boldparagraph{Zero-shot evaluation}
The CAP subset contains substantially more training samples than DADA and Nexar, providing a richer source of supervision. To evaluate zero-shot performance, we train our model on CAP and directly test it on DADA and Nexar without any further fine-tuning. Results are reported in \tabref{tab:zero_shot_eval}, together with performance differences relative to models trained and evaluated on each target dataset. 

Training on CAP transfers well to DADA, yielding improvements across most metrics. This indicates that the scale and diversity of CAP enable the model to learn transferable accident-related cues. In contrast, performance degrades on Nexar, likely due to a larger domain gap in visual appearance and driving conditions, \eg, differences in geography, camera setup, and traffic patterns.

\boldparagraph{Effect of pretraining}
We further investigate whether \ours benefits from pretraining on CAP before adapting to other datasets. As shown in \cref{tab:app_pretrain}, CAP pretraining consistently improves overall performance across DADA, Nexar, and DAD compared with initialization from VideoMAE weights alone. The gains are particularly pronounced on Nexar, where mAUC$^{0.1}$ increases by $5.3$ points, while DADA and DAD improve from 0.485 to 0.510 and from 0.481 to 0.516, respectively. These results indicate that the risk representations learned by \ours on CAP transfer effectively across datasets and provide a strong initialization for downstream accident anticipation.

\begin{table*}
\centering
\caption{\textbf{Results with varying risk functions.} Fast-increasing risk functions with positive $\alpha$ improve longer-horizon anticipation, \ie, $\ge 1$ sec, while slow-increasing functions with negative $\alpha$ perform better at shorter horizons, \ie, $< 1$ sec. $\alpha=5$ achieves the best mAUC$^{0.1}$ performance.}
\label{tab:risk_func_abl}

\centering
\begin{tabular}{cccccccccc}
\toprule
{Increase} & $\alpha$ & AUC$_{0.0s}^{0.1}$ & AUC$_{0.5s}^{0.1}$ & AUC$_{1.0s}^{0.1}$ & AUC$_{1.5s}^{0.1}$ & mAUC$^{0.1}$ & mTTA$^{0.1}$ & mAUC \\
\midrule

\multirow{5}{*}{Fast}
& \textcolor{magenta!70!black}{$10$} 
& 0.893 & 0.796 & 0.487 & 0.180 & 0.488 & 1.162 & 0.832  \\

& \textcolor{red!90!black}{$7$}
& 0.877 & 0.782 & 0.489 & 0.194 & 0.488 & \textbf{1.167} & 0.828  \\


& \textcolor{red!70!black}{$5$}
& 0.899 & 0.803 & \textbf{0.500} & \textbf{0.198} & \textbf{0.501} & 1.164 & 0.830 \\


& \textcolor{red!50!black}{$3$}
& 0.920 & 0.819 & 0.492 & 0.187 & 0.499 & 1.160 & \textbf{0.832}  \\


& \textcolor{orange!70!red}{$1$}
& 0.932 & \textbf{0.827} & 0.453 & 0.170 & 0.483 & 1.139 & 0.830  \\

\midrule

Linear & \textcolor{black}{N/A}
& \textbf{0.936} & 0.817 & 0.426 & 0.166 & 0.470 & 1.154 & 0.827  \\

\midrule

\multirow{5}{*}{Slow}
& \textcolor{blue!35!cyan}{$-1$}
& 0.933 & 0.780 & 0.353 & 0.133 & 0.422 & 1.086 & 0.816  \\


& \textcolor{blue!75!cyan}{$-3$}
& 0.917 & 0.724 & 0.312 & 0.121 & 0.386 & 1.055 & 0.805  \\


& \textcolor{blue!65!black}{$-5$}
& 0.912 & 0.679 & 0.229 & 0.099 & 0.336 & 0.969 & 0.772  \\

& \textcolor{blue!55!black}{$-7$}
& 0.913 & 0.682 & 0.229 & 0.101 & 0.337 & 0.981 & 0.771  \\

& \textcolor{blue!30!black}{$-10$}
& 0.897 & 0.525 & 0.151 & 0.099 & 0.258 & 0.826 & 0.717  \\

\bottomrule
\end{tabular} 
\end{table*}

\begin{table*}
\caption{\textbf{Comparison of continuous risk supervision and binary targets.} Continuous risk supervision consistently outperforms binary supervision across all four datasets.}
\label{tab:app_abl_losses}

\renewcommand{\arraystretch}{1.2}

\centering
\begin{tabular}{ccc|ccccccc}
\toprule 
Dataset & Prog. & BCE & AUC$_{0.0s}^{0.1}$ & AUC$_{0.5s}^{0.1}$ & AUC$_{1.0s}^{0.1}$ &  AUC$_{1.5s}^{0.1}$ & mAUC$^{0.1}$ & mTTA$^{0.1}$  & $s$ \\
\midrule 

\multirow{2}{*}{\rotatebox{90}{\scriptsize CAP}} & \cmark &  \xmark &\textbf{0.899}&\textbf{0.803} & \textbf{0.500} & \textbf{0.198} & \textbf{0.501}& \textbf{1.164} & \textbf{0.733}  \\

& \xmark  & \cmark & 0.848 	& 0.737 & 0.439	& 	0.194 & 0.456 & 1.115 & 0.709 \\
\midrule

\multirow{2}{*}{\rotatebox{90}{\scriptsize DADA}} & \cmark &  \xmark & \textbf{0.902} & \textbf{0.786} & \textbf{0.444} & \textbf{0.224}& \textbf{0.485}& \textbf{1.125} & \textbf{0.763}  \\

& \xmark  & \cmark & 0.850 	& 0.707 & 0.369	& {0.176} & 0.417 & 0.945 & {0.720} \\
\midrule

\multirow{2}{*}{\rotatebox{90}{\scriptsize Nexar}} & \cmark &  \xmark & N/A &\textbf{0.711} & {0.551} & \textbf{0.438} & \textbf{0.567}& \textbf{1.247} & \textbf{0.631}  \\

& \xmark  & \cmark & N/A 	& 0.683 & \textbf{0.576}	& 	0.399 & 0.553 & 1.234 & 0.621\\
\midrule

\multirow{2}{*}{\rotatebox{90}{\scriptsize DAD}} & \cmark &  \xmark &\textbf{0.705}&\textbf{0.697} & \textbf{0.444} & \textbf{0.302} & \textbf{0.481}& {1.809} & N/A  \\

& \xmark  & \cmark & 0.667 	& 0.629 & 0.405	& 	0.275 & 0.436 & \textbf{1.832} & N/A \\

\bottomrule 
\end{tabular} 
\end{table*}

\subsection{Analysis study}
\label{sec:ablations}

Our analysis studies a direct comparison of using progressive risk estimation and binary labels, multirun results to reduce bias, and the ability of the proposed Separation Score to capture differences in the global behavior of the models.

\begin{table*}
\caption{\textbf{Multirun training results of our method on CAP.}}
\label{tab:multirun_ours}

\centering
\begin{tabular}{ccccccccc}
\toprule
Seed & AUC$_{0.0s}^{0.1}$ & AUC$_{0.5s}^{0.1}$ & AUC$_{1.0s}^{0.1}$ &
AUC$_{1.5s}^{0.1}$ & mAUC$^{0.1}$ & mTTA$^{0.1}$ & mAUC & mAP \\
\midrule

42 (default)
& 0.899 & 0.803 & 0.500 & 0.198 & 0.501 & 1.164 & 0.830 & 0.861 \\

123
& 0.892 & 0.797 & 0.513 & 0.210 & 0.507 & 1.185 & 0.835 & 0.864 \\

2024
& 0.900 & 0.786 & 0.455 & 0.190 & 0.477 & 1.140 & 0.836 & 0.857 \\

3407
& 0.878 & 0.783 & 0.489 & 0.180 & 0.484 & 1.166 & 0.836 & 0.856 \\

9876
& 0.894 & 0.792 & 0.485 & 0.188 & 0.488 & 1.160 & 0.832 & 0.856 \\

\midrule

Mean
& 0.893
& 0.792
& 0.488
& 0.193
& 0.491
& 1.163
& 0.834
& 0.859 \\

(std)
&(0.008)
&(0.008)
&(0.019)
&(0.010)
&(0.011)
&(0.014)
&(0.002)
&(0.003) \\

\bottomrule
\end{tabular} 
\end{table*}

\begin{table*}[h]
\caption{\textbf{Performance across varying FPR.} Despite drops at low FPR, our method maintains timely warnings, achieving $0.8$\,s mTTA at FPR $\leq 0.01$.}
\label{tab:abl_fpr}

\centering
\begin{tabular}{llcccccc}
\toprule 
{Dataset} & $\lambda$ & AUC$_{0.0s}^{\lambda}$ &  AUC$_{0.5s}^{\lambda}$ & AUC$_{1.0s}^{\lambda}$ &  AUC$_{1.5s}^{\lambda}$ & mAUC$^{\lambda}$ & 
 mTTA$^{\lambda}$ \\
\midrule 

\multirow{3}{*}{CAP}
  & 0.01 &   0.755 & 0.573 & 0.200 & 0.050 & 0.274 & 0.923 \\
  & 0.1  &   0.899 & 0.803	& 0.500	& 0.198	& 0.501 & 1.164 \\
  & 1.0  &   0.976 & 0.945 & 0.851 & 0.692 & 0.830 & 1.819 \\
\midrule

\multirow{3}{*}{DADA}
  & 0.01  &    0.765	& 0.511 & 0.167	& 0.053	& 0.244  & 0.917 \\
  & 0.1   &    0.902	& 0.786	& 0.444	& 0.224	& 0.485  & 1.125 \\
  & 1.0   &    0.975	& 0.949	& 0.819	& 0.655	& 0.808  & 1.597 \\

\bottomrule 
\end{tabular}
\end{table*}

\begin{table*}
\caption{\textbf{Performance across varying anticipation-horizon ($H$) parameter.}}
\label{tab:th_exp}

\centering
\begin{tabular}{lcccccccc}
\toprule 
$H$  & AUC$_{0.0s}^{0.1}$ & AUC$_{0.5s}^{0.1}$ & AUC$_{1.0s}^{0.1}$ & AUC$_{1.5s}^{0.1}$ & mAUC$^{0.1}$ & mTTA$^{0.1}$ & mAUC  \\
\midrule 

1.0  & \textbf{0.910} & \textbf{0.813} & 0.496 & 0.191 & 0.500 & \textbf{1.183} & \textbf{0.835} \\

2.0  & {0.899} & 0.803 & \textbf{0.500} & \textbf{0.198} & \textbf{0.501} & 1.164 & 0.830 \\

3.0  & {0.899} & 0.794 & 0.498 & 0.188 & 0.492 & 1.138 & 0.834 \\

4.0  & {0.890} & 0.796 & 0.496 & \textbf{0.198} & 0.497 & 1.177 & 0.833 \\

5.0  & {0.899} & 0.800 & 0.487 & 0.180 & 0.489 & 1.178 & 0.829 \\

\bottomrule 
\end{tabular}
\end{table*}

\boldparagraph{Risk functions}
We experiment with different risk functions by varying the $\alpha$ parameter from \cref{eq:risk_target_exp}, as illustrated in \cref{fig:risk-targets-wrap}, including a linear baseline. 
Quantitative results on the CAP dataset are reported in \cref{tab:risk_func_abl}. The linear risk function provides a strong and competitive baseline across metrics. We observe a clear trade-off induced by the shape of the risk function: exponential functions with positive $\alpha$ improve performance at longer anticipation horizons, reflected by higher AUC$_{1.0s}$ and AUC$_{1.5s}$, whereas negative $\alpha$ values yield stronger performance at shorter horizons, particularly on AUC$_{0.0s}$. This provides control over the anticipation behavior of the model. We choose $\alpha=5$, which achieves the best mAUC$^{0.1}$ while maintaining competitive performance across the remaining metrics.

\boldparagraph{Comparison of continuous risk labels and binary targets}
We begin our analysis by comparing our continuous risk formulation with the dominant paradigm of binary supervision. Results across all four datasets are reported in \cref{tab:app_abl_losses}. Continuous risk supervision consistently outperforms binary supervision on every dataset, highlighting the importance of explicitly modeling risk progression.

\boldparagraph{Multirun evaluation}
While prior accident anticipation methods typically report results from a single training run, we additionally evaluate \ours across five randomly selected seeds to assess the robustness of the results and reduce the influence of initialization-specific variance. 

In \cref{tab:multirun_ours}, we present mean and std values for standard metrics. \ours achieves \(0.491\pm0.011\) mAUC\(^{0.1}\) and \(1.163\pm0.014\) mTTA\(^{0.1}\), remaining close to the default-seed result and exhibiting low variance.

\boldparagraph{Varying FPR}
By default, we evaluate our method at FPR $\leq 0.1$. In \cref{tab:abl_fpr}, we further report performance under both stricter (FPR $\leq 0.01$) and more lenient (FPR $\leq 1$) constraints. When the FPR is constrained to low values, performance drops substantially, particularly for long-horizon predictions. Nevertheless, the mTTA results indicate that our method can still issue warnings within a reasonable time window, achieving above $0.8$\,s on both datasets even under the strictest setting.

\boldparagraph{Varying anticipation-horizon duration}
We study the sensitivity of \ours to the anticipation horizon $H$ in \cref{tab:th_exp}. Performance remains stable across a wide range of horizon values, indicating that our formulation is not sensitive to a specific choice of $H$. Shorter horizons generally favor near-accident prediction and earlier anticipation, with $H=1$ achieving the highest AUC at 0.0 and 0.5 seconds as well as the best mTTA. We use $H=2$ seconds by default, which provides the best overall mAUC$^{0.1}$ while maintaining strong performance across all anticipation horizons.

\begin{table*}[h]
\caption{\textbf{Performance across varying backbone size.} We present separate results using default (above) and RiskProp (below) evaluation strategies on CAP. FPS is measured using the standard sliding-window inference pipeline for each method.}
\label{tab:abl_backbone}

\centering
\begin{tabular}{lcccccc}
\toprule 
Backbone  & mAUC$^{0.1}$ & 
 mTTA$^{0.1}$ & mAUC & mAP & \# Params (M) & FPS  \\
\midrule 

VideoMAE-L  & {0.501} & 1.164 & 0.830 & 0.861 & 306 & 14.44 \\

VideoMAE-B  & {0.462} & 1.153 & 0.824 & 0.850 & 90 & 47.5 \\

VideoMAE-S  & {0.401} & 1.099 & 0.804 & 0.826 & 22 & 94.8 \\

X3D-M  & {0.311} & 0.903 & 0.757 & 0.784 & 6.1 & 108.8 \\

\midrule
\midrule

RiskProp  & 0.483 & 1.207 & 0.853 & 0.890 & 32 & - \\

\midrule

VideoMAE-L  & {0.584} & 1.254 & 0.876 & 0.906 & 306 & 14.44 \\

VideoMAE-B  & {0.568} & 1.236 & 0.875 & 0.904 & 90 & 47.5 \\

VideoMAE-S  & {0.496} & 1.159 & 0.858 & 0.891 & 22 & 94.8 \\

X3D-M  & {0.352} & 0.974 & 0.798 & 0.837 & 6.1 & 108.8 \\

\bottomrule 
\end{tabular}
\end{table*}

\begin{table*}
\caption{\textbf{Sequence-level evaluation on CAP and DADA}. We report mean pre-anomaly risk $s_{\mathrm{pre}}$, pre-anomaly score variability $\sigma_{\mathrm{pre}}$, mean post-anomaly risk $s_{\mathrm{post}}$, the Separation Score $s$, and Temporal Ordering Accuracy with $\delta=0.5\,\mathrm{s}$. Each measure is computed per video and averaged over eligible videos. Constant-score references illustrate why TOA must be interpreted alongside risk levels.}
\label{tab:separation_score_ablations}

\centering
\begin{tabular}{llccccc}
\toprule 
& Model & $s_{\text{pre}}$ $\downarrow$ & $\sigma_{pre}$ $\downarrow$ & $s_{\text{post}}$ $\uparrow$ & $s$ $\uparrow$  & TOA $\uparrow$ \\
\midrule 

\multirow{4}{*}{\rotatebox{90}{\scriptsize CAP}} 
& BCE      & 0.348 & 0.137 & 0.782 & 0.717 & 0.885  \\
& RiskProp~\cite{zou2026riskprop} & 0.493 & \textbf{0.128} & \textbf{0.792} & 0.649 & 0.816 \\
& PRE-ACT~\cite{preact2026hicsonmez} & 0.313 & 0.131 & 0.775 & 0.731 & 0.898 \\
& \ours  & \textbf{0.285} & 0.130 & 0.753 & \textbf{0.734} & \textbf{0.907} \\

\midrule 

\multirow{4}{*}{\rotatebox{90}{\scriptsize DADA}} 
&BCE      & 0.212 & \textbf{0.102} & 0.635 & 0.711 & 0.880  \\
&RiskProp~\cite{zou2026riskprop} & 0.566 & 0.146 & \textbf{0.835} & 0.635 & 0.863 \\
& PRE-ACT~\cite{preact2026hicsonmez} & 0.302  & 0.153  & 0.770  & 0.734  & \textbf{0.888}  \\
&\ours  & \textbf{0.204} & 0.114 & 0.698 & \textbf{0.747} & 0.875  \\

\midrule
\midrule

\multirow{2}{*}{ } & Constant 0 & 0.000	& 0.000	& 0.000 & 0.500	& 1.000	 \\
& Constant 1 & 1.000	& 0.000 & 1.000	& 0.500	& 1.000	 \\

\bottomrule 
\end{tabular}
\end{table*}

\boldparagraph{Experiments with varying backbones}
In \cref{tab:abl_backbone}, we evaluate \ours with backbones of varying capacity. Performance consistently improves with stronger video representations, with VideoMAE-L achieving the best overall results. Nevertheless, \ours remains effective with substantially smaller models while providing a favorable efficiency--accuracy trade-off: VideoMAE-B reduces the parameter count by more than $3\times$ and increases inference speed from 14.4 to 47.5 FPS, whereas the lightweight X3D-M variant reaches 108.8 FPS with only 6.1M parameters. These results show that our formulation is not tied to a specific backbone and can be adapted to different computational budgets.

As the default \ours configuration uses VideoMAE-L, it has substantially more parameters than RiskProp. To enable a more controlled comparison, we evaluate \ours with backbones of varying capacity using the matched RiskProp evaluation protocol. 
As shown in \cref{tab:abl_backbone}, \ours with VideoMAE-S achieves a higher mAUC$^{0.1}$ than RiskProp (0.496 vs. 0.483), while using 22M parameters instead of 32M, corresponding to approximately 31\% fewer parameters. This indicates that the performance gains are not simply due to the larger default VideoMAE-L backbone.

\begin{figure*}[!tp]
\centering
\input{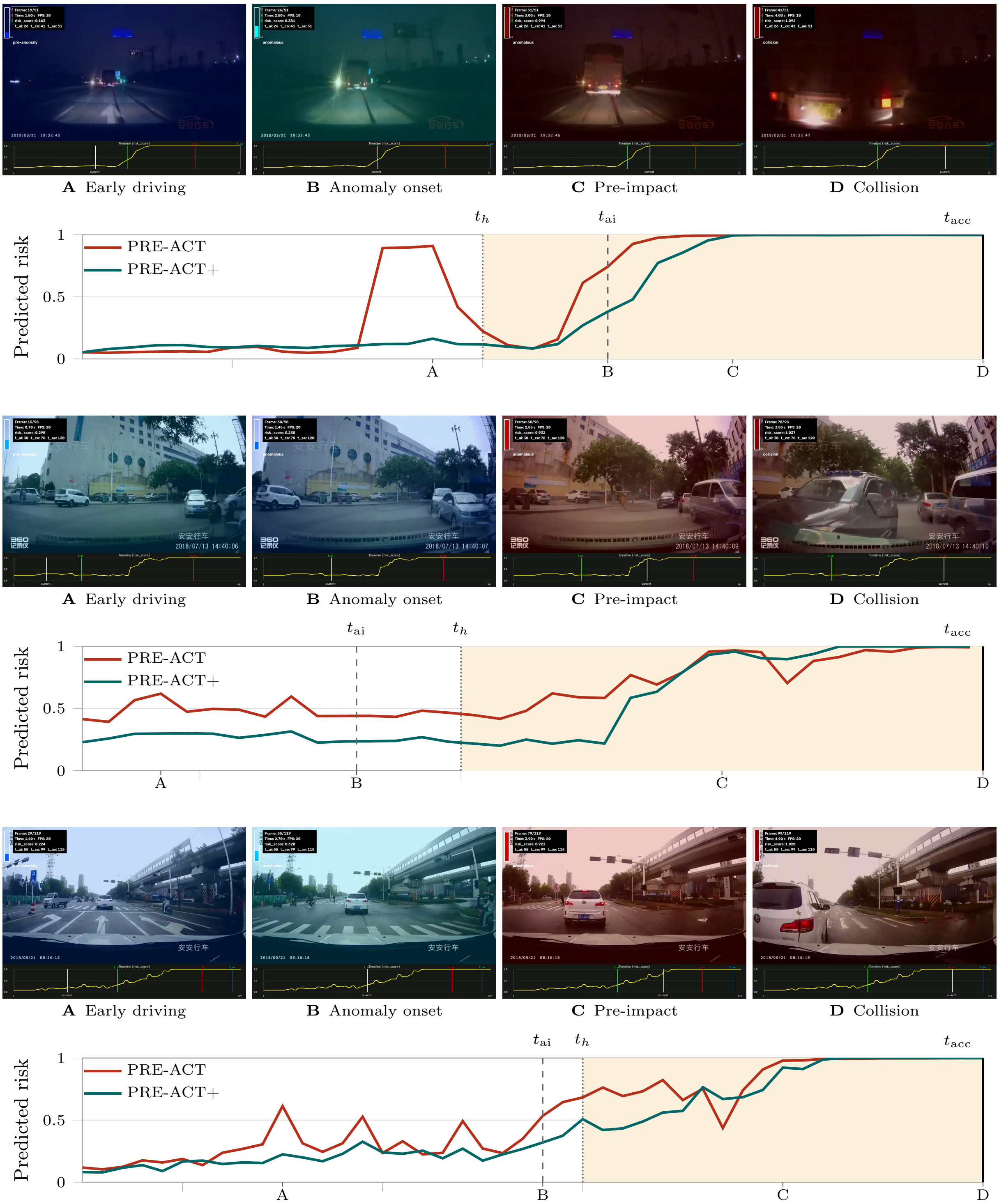}
\caption{\textbf{Qualitative results of \ours and current state-of-the-art model, PRE-ACT, on three CAP videos.} Shaded regions mark the \textit{critical zone}.}
\label{fig:preact_qualitative}
\end{figure*}

\boldparagraph{Sequence-level evaluation}
\cref{tab:separation_score_ablations} compares sequence-level predictions of BCE, RiskProp, PRE-ACT, and PRE-ACT+ on CAP and DADA. PRE-ACT+ achieves the lowest mean pre-anomaly risk and the highest Separation Score on both datasets. On CAP, it also achieves the highest TOA, while RiskProp has slightly lower pre-anomaly variability. On DADA, PRE-ACT achieves the highest TOA, whereas BCE has the lowest pre-anomaly variability. PRE-ACT+ therefore improves the separation between pre-anomaly and post-anomaly predictions, although it does not lead on every measure.

\begin{figure*}[t]
\centering
\input{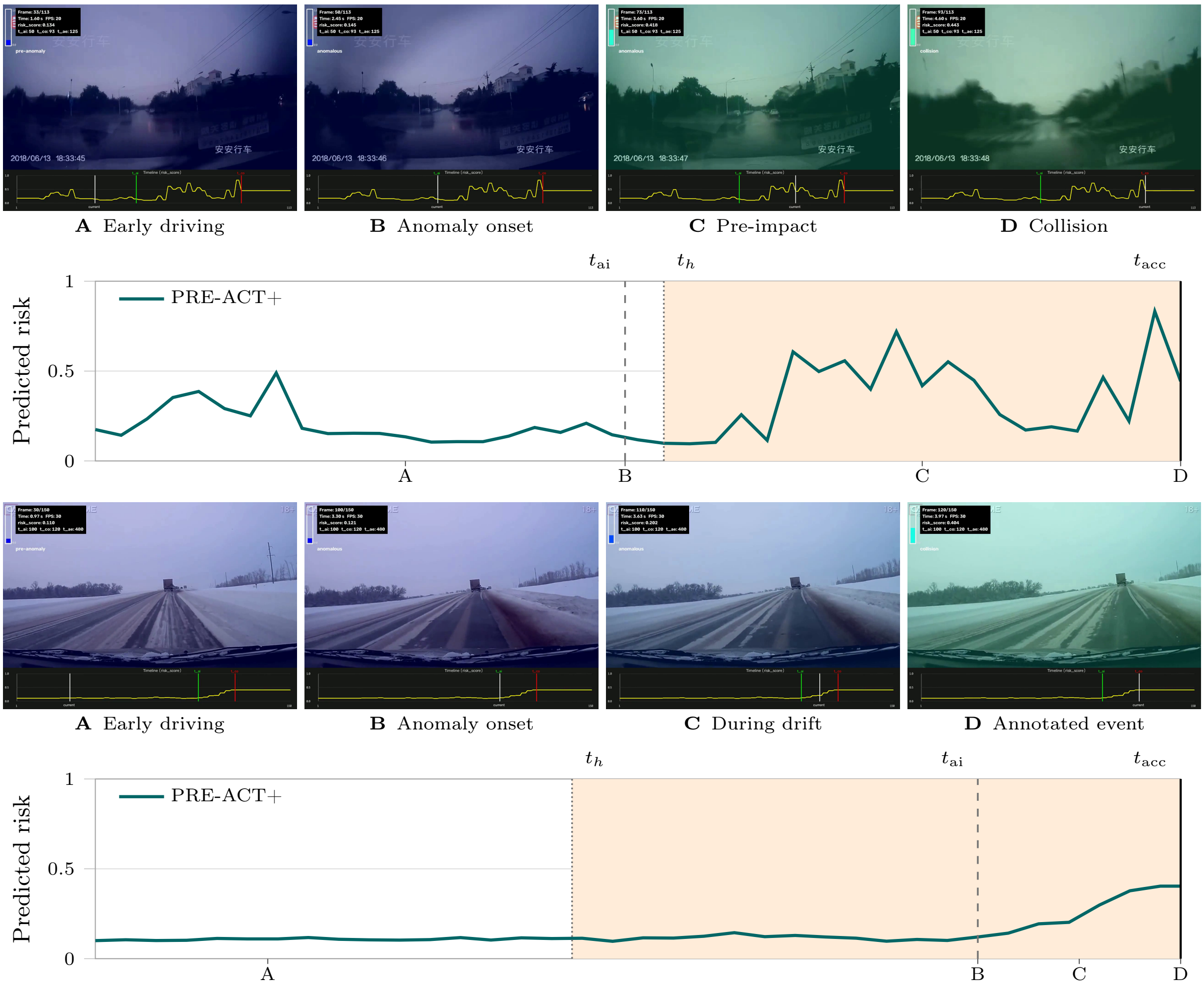}
\caption{\textbf{Example failure cases of \ours due to low visibility in a rainy weather condition (TOP), and ego-only accident on a snowy road.} Shaded region mark the \textit{critical zone}.}
\label{fig:preact_failure}
\end{figure*}

\subsection{Qualitative Results}
\label{sec:visual_res}

In \cref{fig:preact_qualitative}, we compare PRE-ACT and \ours on three CAP videos. In the first video, PRE-ACT produces a large risk spike before the annotated anomaly onset. \ours keeps its predictions low during this period and raises them as the accident approaches. In the second video, PRE-ACT assigns relatively high scores even before the anomaly begins, then briefly drops its prediction shortly before impact. \ours reduces these early scores and outputs an increasing risk prediction in the critical zone. The third video shows a similar improvement, with fewer early spikes and a smaller decrease after the anomaly onset. Both models reach high scores near impact, but \ours provides a more stable estimate of how risk changes throughout these sequences.

\cref{fig:preact_failure} shows two failure cases of \ours. In the first example, \ours raises its risk estimate after anomaly onset, but the prediction fluctuates substantially as the collision approaches under poor visibility in rainy weather. The model fails to maintain a consistently high risk estimate during the final approach to impact. The second video shows a failure case in which the ego vehicle drifts on a snowy road without colliding with another vehicle. Although the score rises as the drift develops, the predicted risk remains moderate close to the annotated event. This example highlights the need to recognize dangerous ego-vehicle motion even when no collision with another vehicle occurs.

\section{Conclusion}
\label{sec:conc}

We present \ours, which extends our previous work PRE-ACT by directly predicting continuous accident risk without binary classification or preference-ranking objectives. Experiments on CAP, DADA, Nexar, and DAD show improved overall anticipation performance over PRE-ACT and other compared methods. Our analysis of risk functions further shows how the target shape affects the trade-off between short- and long-horizon anticipation. We also demonstrate that pretraining on CAP improves downstream performance after fine-tuning, while zero-shot evaluation provides evidence of transfer across datasets.

To assess predictions throughout each sequence, we complement the Separation Score introduced in PRE-ACT with pre-anomaly score variability and Temporal Ordering Accuracy. Together, these measures reveal differences in premature risk activation, score variability, and temporal ordering that conventional evaluation windows can overlook. Our failure cases also expose challenges under poor visibility and during ego-vehicle drift, motivating further investigation of how anticipation models recognize danger across different accident scenarios.

\boldparagraph{Discussion}
Although \ours improves anticipation performance across several benchmarks, our experiments address accident anticipation as a video monitoring task. Real-world driving safety also depends on driver state, vehicle dynamics, and sensor reliability, and further work is needed to understand how visual risk estimates should be combined with these sources of information. Our runtime measurements on high-end GPUs also need to be complemented by evaluations on onboard hardware, where latency, memory, and power constraints may differ substantially. Beyond these deployment considerations, the dependence on annotated accident videos and the performance gaps observed with zero-shot evaluation motivate two directions for future work.

\textit{Reducing dependence on labeled data.}
Collecting diverse accident videos and annotating event times require considerable effort, limiting the availability of training data for new driving settings. Self-supervised pretraining on unlabeled driving videos, followed by supervised learning from a smaller set of annotated accidents, could reduce this dependence. Evaluating performance under progressively smaller annotation budgets would help establish how much labeled data is needed to maintain accurate anticipation and low false-alarm rates. Another direction is to develop unsupervised anticipation models that eliminate the need for accident-specific annotations. A simple baseline could track the ego vehicle and surrounding entities in a common coordinate system and estimate collision risk from potential intersections of their predicted trajectories, accounting for both position and timing. This would provide an initial test of whether motion information alone can support accident anticipation without explicit accident supervision.  

\textit{Improving cross-domain generalization.}
Our cross-dataset experiments show that strong performance on one dataset does not always carry over to another. Training on more diverse driving data and adapting models using unlabeled videos from a target setting could help address differences in camera viewpoints, road conditions, and traffic patterns. Evaluating both zero-shot transfer and adaptation without target labels would clarify how reliably these models can anticipate accidents in unfamiliar environments.

\backmatter

\section*{Declarations}

\subsection*{Funding}
Eray Çakar and Fatma Güney are funded by the European Union
(ERC, ENSURE, Grant Agreement No. 101116486).
Views and opinions expressed are those of the authors only
and do not necessarily reflect those of the European Union
or the European Research Council. Neither the European Union
nor the granting authority can be held responsible for them.

\subsection*{Competing interests}
The authors declare that they have no competing interests.

\subsection*{Ethics approval and consent to participate}
Not applicable.

\subsection*{Consent for publication}
Not applicable.

\subsection*{Availability of data, materials and code}
The datasets used in this study, including MM-AU (CAP and DADA),
Nexar, and DAD, are available from their respective providers,
subject to their access and license conditions. The source code and pretrained
models will be made publicly available at
\url{https://github.com/giddyyupp/PRE-ACT-plus}.

\subsection*{Author contributions}
Samet Hicsonmez and Eray Çakar contributed to the methodology,
implementation, and experiments. Nermin Samet and Fatma Güney
contributed to research supervision and guidance. All authors
contributed to manuscript preparation, reviewed the manuscript,
and approved the final version.


\bibliography{refs, related_work}

\end{document}